%% file: main.tex
\documentclass[10pt,twocolumn,letterpaper]{article}
\PassOptionsToPackage{table,dvipsnames}{xcolor}
\usepackage[pagenumbers]{cvpr}
\usepackage{times}
\usepackage{latexsym}
\usepackage[T1]{fontenc}
\usepackage[utf8]{inputenc}
\usepackage{microtype}

\input{math_commands.tex}

\usepackage{graphicx}
\usepackage{booktabs}
\usepackage{multirow}
\usepackage{array,tabularx}
\usepackage{placeins}
\definecolor{cvprblue}{rgb}{0.21,0.49,0.74}
\usepackage[breaklinks,colorlinks,allcolors=cvprblue]{hyperref}
\def\confName{CVPR}
\def\confYear{2027}

\graphicspath{{figures/}}

\definecolor{MMScategorybg}{gray}{0.945}

\newcommand{\MMSPanel}[2]{%
  \multicolumn{#1}{l}{\rule[-2pt]{0pt}{13pt}\textbf{#2}}\\
}
\newcommand{\MMSCategory}[2]{%
  \rowcolor{MMScategorybg}%
  \multicolumn{#1}{l}{\rule[-2pt]{0pt}{11pt}\textbf{#2}}\\
}

\title{Beyond Text Scripts: MMScript for Evidence-Grounded
Video-to-Multimodal-Script Generation}

\author{
  Yujiao Shen, Yitian Hu, Linfan Dai \\
  ByteDance
}

\hypersetup{
  pdftitle={Beyond Text Scripts: MMScript for Evidence-Grounded Video-to-Multimodal-Script Generation},
  pdfauthor={Yujiao Shen, Yitian Hu, Linfan Dai}
}

\begin{document}

\maketitle

\begin{abstract}
We introduce Video-to-Multimodal-Script, a multimodal understanding
task that converts narrative videos into structured scripts with
visual evidence. Each script combines scenes, shots, character
actions, and speaker-attributed dialogue with character and scene
reference images aligned by identity and time.
We build MMScriptBench, a human-verified benchmark of 849 instances
from 10 works spanning short dramas, comic dramas, and feature films,
totaling 24.28 hours, to evaluate content accuracy, grounding, and
media evidence quality.
We develop a construction pipeline that uses past-episode context
and provides supervision for MMScriptor, a model for direct
multimodal-script prediction. MMScriptor improves over its
Seed-2.0-Lite~\citep{bytedanceseed2026seed20} backbone by 7.43 Overall points.
With shared reference media, MMScript-conditioned reconstructions
are preferred over those produced using a recent video-to-script
baseline in 72.9\% of pairwise comparisons.
MMScript-derived supervision also improves subject fidelity and
motion smoothness in video generation.
\end{abstract}

\begin{figure*}[t]
\centering
\includegraphics[width=\linewidth]{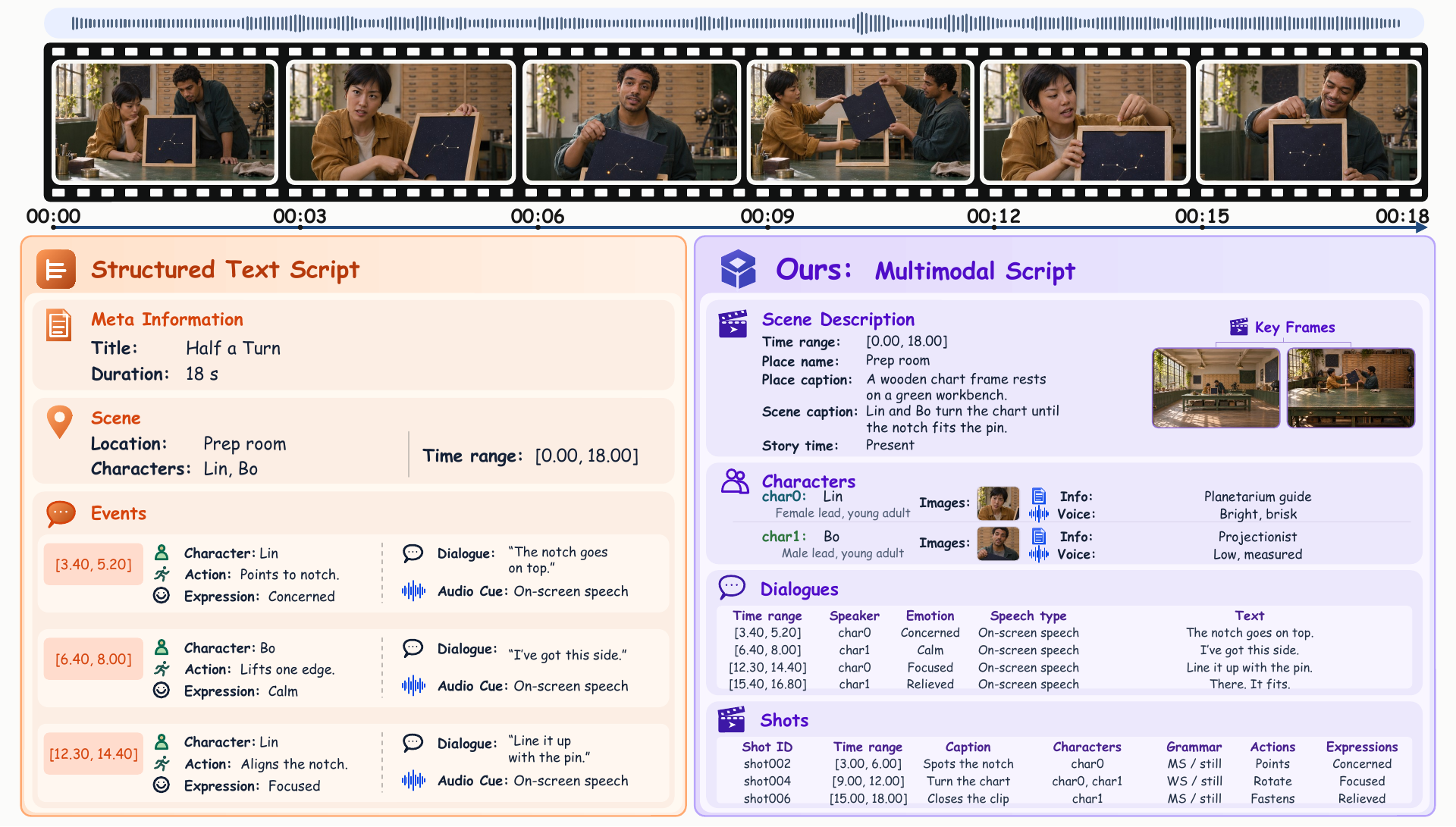}
\caption{\textbf{From Text Scripts to MMScript.} MMScript augments structured narrative descriptions with character and scene reference images, linked to the corresponding entities and temporal spans in the source video.}
\label{fig:teaser}
\end{figure*}

\input{sections/01_introduction}
\input{sections/02_related_work}
\input{sections/03_mmscript}
\input{sections/04_experiments}
\FloatBarrier
\input{sections/05_conclusion}
\input{sections/06_limitations}
\input{sections/07_acknowledgments}

{
\small
\bibliographystyle{ieeenat_fullname}
\bibliography{references}
}

\clearpage
\appendix
\twocolumn[{
\begin{minipage}{\textwidth}
\input{appendix/full_diagnostics}
\end{minipage}
}]
\clearpage
\input{appendix/training_data}
\input{appendix/extended_related_work}
\input{appendix/evaluation_details}
\input{appendix/implementation_details}
\input{appendix/human_annotation}
\input{appendix/ethical_considerations}

\clearpage
\onecolumn
\input{appendix/inference_prompts}

\end{document}

%% file: math_commands.tex
\usepackage{amsmath,amsfonts,bm}

\def\eqref#1{equation~\ref{#1}}
\def\1{\bm{1}}

\DeclareMathAlphabet{\mathsfit}{\encodingdefault}{\sfdefault}{m}{sl}
\SetMathAlphabet{\mathsfit}{bold}{\encodingdefault}{\sfdefault}{bx}{n}

%% file: sections/01_introduction.tex
\section{Introduction}

Recent advances in video understanding produce increasingly detailed and structured representations of audiovisual narratives~\citep{yao2026timechatcaptioner,tencent2026scriptavideo,asgarov2026nest,ren2024timechat,mahon2024modular}. These approaches organize content into temporally grounded events, character-centered descriptions, and hierarchical scripts~\citep{geng2025longvale,he2024storyteller,pu2026omniscript,liang2025videvent,kim2026narrascene}, connecting actions and dialogue across shots and scenes. Such scripts make a model's interpretation of the narrative available for inspection.

Alongside narrative structure, a video representation can preserve the visual appearance of characters and settings. In narrative videos, retaining this visual information allows narrative descriptions to be examined alongside images of the characters and settings they refer to. This motivates an understanding output in which source images are linked to the corresponding narrative elements, becoming part of the script itself. Producing this coherent multimodal artifact requires jointly recovering narrative descriptions, visual references, and their associations.

We introduce Video-to-Multimodal-Script, which produces MMScript: hierarchical scripts combining speaker-attributed dialogue, character and scene reference images, and vocal descriptions, with entity and temporal links to the source video. MMScriptBench contains 849 annotated instances from 10 works across short dramas, comic dramas, and feature films (24.28 hours). Existing benchmarks evaluate semantic coverage, temporal localization, and character or dialogue understanding~\citep{pu2026omniscript,yao2026timechatcaptioner,geng2025longvale,raajesh2024micap,chen2026capricorn,chen2026diadem,zhang2025seriesbench}. MMScriptBench jointly evaluates content accuracy, temporal--identity grounding, and media evidence quality.

The MMScript pipeline combines current audiovisual evidence with past-episode context, retrieving character and location records to interpret the episode and select source images. We train MMScriptor through supervised fine-tuning of Seed-2.0-Lite~\citep{bytedanceseed2026seed20} on pipeline-derived scripts and understanding and consistency-correction tasks. It directly predicts scripts and visual reference selections, which are resolved to source images.

On MMScriptBench, MMScriptor gains 7.43 Overall points over Seed-2.0-Lite~\citep{bytedanceseed2026seed20}; the pipeline improves Gemini 3.7 Flash~\citep{googledeepmind2026gemini37flash} by 7.98 over direct generation. MMScriptor's gains concentrate in shot descriptions, dialogue, and character references; scene-reference selection remains challenging. History effects vary by model and prediction dimension. In video reconstruction, MMScript is preferred over OmniScript~\citep{pu2026omniscript} in 79.5\% of comparisons without reference media and 72.9\% with shared reference media.

Our contributions can be summarized as follows:
\begin{itemize}
    \item \textbf{Task and representation.}
    We introduce Video-to-Multimodal-Script, a narrative video
    understanding task that jointly recovers structured narrative
    descriptions, character and scene reference images, and their
    entity and temporal associations.

    \item \textbf{Benchmark and evaluation.}
    We construct MMScriptBench, a human-verified benchmark spanning
    short dramas, comic dramas, and feature films, with joint
    evaluation of content accuracy, temporal and identity grounding,
    and media evidence quality.

    \item \textbf{Pipeline and model.}
    We develop an MMScript construction pipeline and train
    MMScriptor for direct multimodal-script prediction.
    Our experiments analyze script quality and historical context,
    and evaluate MMScript as both generation conditions and training
    supervision for downstream video generation.
\end{itemize}

%% file: sections/02_related_work.tex
\section{Related Work}

\paragraph{Video-to-Script Generation.}
Fine-grained video description methods encode shot and event content, temporal boundaries, and audiovisual details~\citep{yang2023vid2seq,han2023shot2story,geng2025longvale,chen2025avocado,tang2025videosalmonn2,wang2026avscap,wu2026avcap}.
Character-aware descriptions address identities and dialogue, while structured video memories retain event and entity context~\citep{han2023autoadii,ye2025focusedad,he2024storyteller,raajesh2024micap,fan2024videoagent,chen2026em2mem,li2026magicvideo}.
Video datasets and benchmarks cover scene organization, character relations, narration, temporal grounding, and cross-episode understanding~\citep{huang2020movienet,vicol2018moviegraphs,yue2025movie101v2,soldan2022mad,asgarov2026nest,zhang2025seriesbench,chen2026capricorn}.
OmniScript~\citep{pu2026omniscript} represents cinematic videos as temporally grounded scripts describing characters, actions, dialogue, and audio cues.
Script-a-Video~\citep{tencent2026scriptavideo} organizes audiovisual descriptions into reference, shot, event, and global streams linked by identity and time.
MMScript integrates episode structure and cross-episode context with visual references and structured descriptions of vocal characteristics, enabling joint evaluation of narrative content and its associated visual evidence.

\paragraph{Script-Guided Video Generation.}
Structured scripts and shot-level plans specify scene content, entity layouts, and shot transitions for narrative video generation~\citep{lin2023videodirectorgpt,zhao2024moviedreamer,meng2025holocine,chen2026cinecrew,mu2026scriptall,zhang2025stagegeneration,guo2026shotplan}.
Reference-guided methods and datasets pair narrative descriptions with subject images and cross-shot grounding, while memory-based systems select and reuse entity references across shots~\citep{deng2025magref,zhang2026muss,wang2025multishotmaster,qiu2025animeshooter,zhou2026videomemory,lai2026groundshot,wei2026complementary}.
Multimodal conditioning supports speaker-driven animation and synchronized audiovisual synthesis, while generation benchmarks evaluate entity fidelity, reference correspondence, and narrative continuity~\citep{huang2026unityshots,kong2025multitalk,hu2025harmony,he2026entitybench,zhang2026multirefcompass,chen2026directorbench,wang2026personashot,shi2026dramachain}.
We investigate how complete multimodal scripts extracted from narrative videos support downstream generation.

%% file: sections/03_mmscript.tex
\section{MMScript: Evidence-Grounded Multimodal Narrative Representation}
\label{sec:mmscript}

\subsection{MMScript Representation}
\label{sec:mmscript_representation}

\begin{figure*}[t]
\centering
\includegraphics[width=\linewidth]{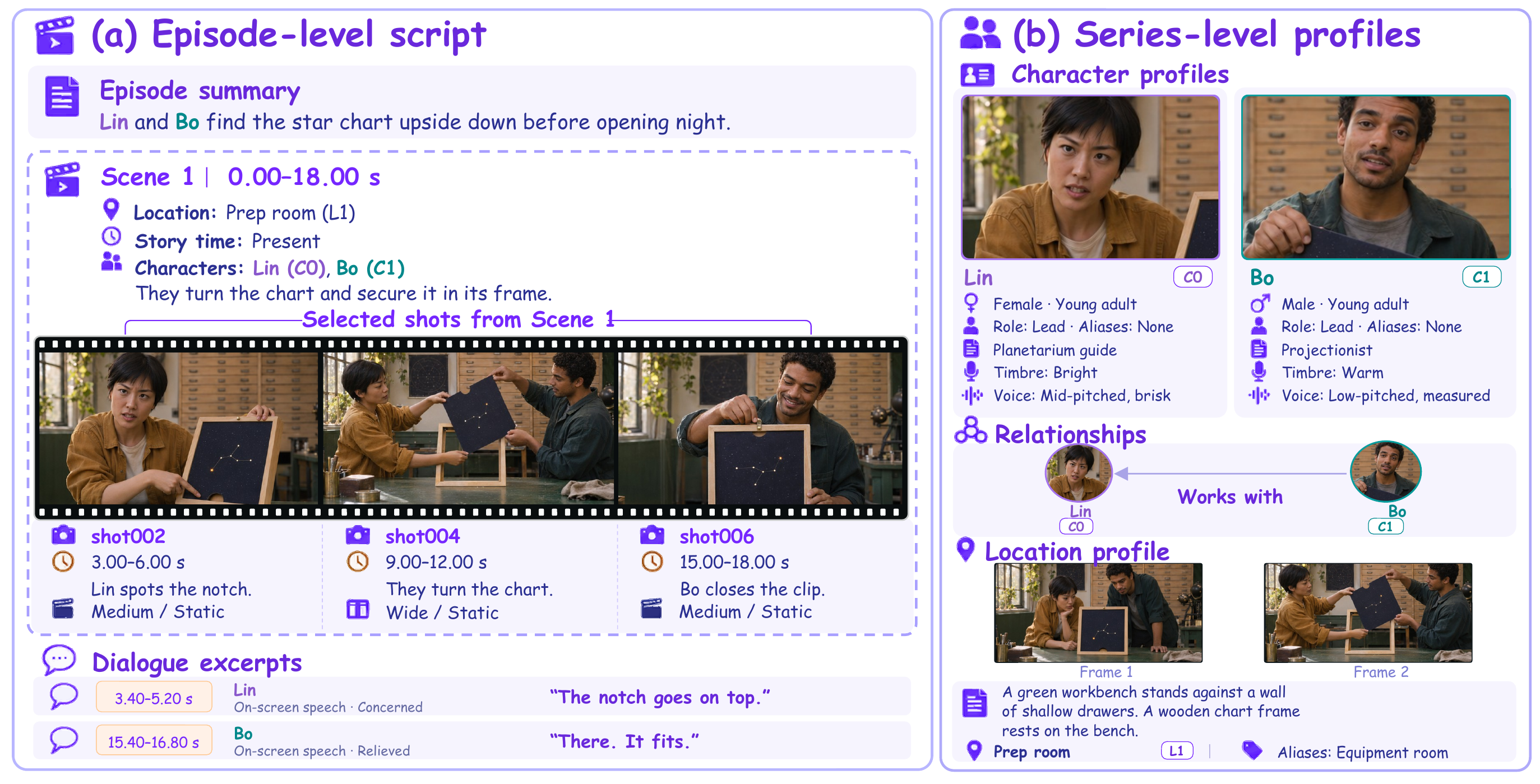}
\caption{\textbf{An Example of Multimodal Script.} (a) The episode-level script groups shots and speaker-attributed dialogue by scene. (b) The series-level profiles describe character voices and relationships and provide reference images for characters and locations.}
\label{fig:mmscript_example}
\end{figure*}

We define MMScript as a hierarchical representation of narrative
video that combines structured script annotations with source-grounded
visual references and descriptions of vocal characteristics. As illustrated in Figure~\ref{fig:mmscript_example},
it contains an episode synopsis, a temporally ordered hierarchy
of scenes and shots,  character profiles, and a relation graph.
Scenes specify location, story time, participating characters,
and speaker-attributed dialogue; shots describe actions,
expressions, and cinematography.

The visual component includes character reference images and
representative scene frames. Character profiles describe vocal characteristics,
while dialogue records specify speech content, speaker identity, emotion,
and speech type.
Shared entity identifiers, timestamps, and time intervals link
these references to the corresponding script elements, specifying
which entities they depict and where they occur in the video.
Recurring entities retain consistent identifiers across episodes. Given a narrative episode and its reference shot partition, the generation task is to organize audiovisual evidence into a coherent MMScript, using past-episode context when available.

\subsection{MMScript Generation Pipeline}
\label{sec:generation}

\begin{figure*}[t]
\centering
\includegraphics[width=\linewidth]{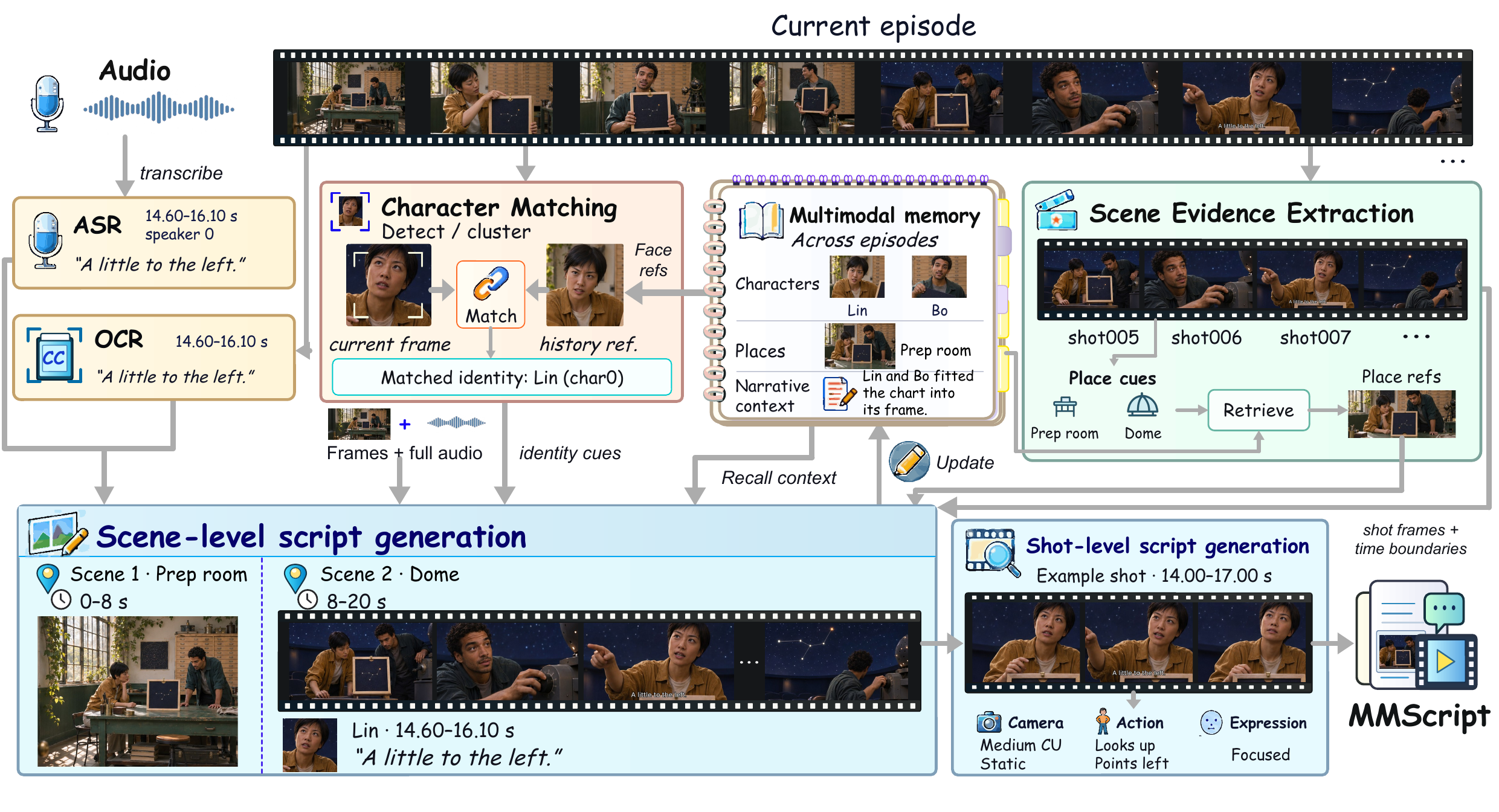}
\caption{\textbf{MMScript Generation Pipeline.} The pipeline integrates audiovisual evidence with multimodal memory from preceding episodes to produce a hierarchical script with speaker-attributed dialogue, shot-level descriptions, and source-grounded visual references. Current-episode information updates memory for subsequent episodes.}
\label{fig:method_pipeline}
\end{figure*}

The MMScript pipeline (Figure~\ref{fig:method_pipeline}) processes episodes sequentially, combining audiovisual evidence and memory to produce scripts with source-grounded visual references.

\paragraph{Multimodal memory.}
We maintain character and location records that pair textual descriptions with representative images from preceding episodes. Character records store names, aliases, and accumulated narrative information; location records store place descriptions and visual cues. Memory also includes the preceding episode's synopsis and scene descriptions, accumulated character relations, and story-time information. We detect and cluster faces in the current episode and match them to historical character references. Matched references and unidentified face candidates provide identity cues, while current place cues guide the selection of historical location references. Selected images accompany their textual descriptions as input to the multimodal model. Historical relations inform relation extraction. After each episode, we update entity records and narrative context with new observations.

\paragraph{Multimodal script construction.}
We detect shot boundaries and extract current-episode place cues. Conditioned on memory, we combine timestamped frames, full-episode audio, ASR transcripts, and OCR subtitles to generate an episode synopsis, scenes, and speaker-attributed dialogue. Scene boundaries follow changes in location or story time and align with shot boundaries. Dialogue includes temporal intervals, emotion, and speech type; audio also informs character-level vocal descriptions. We then describe each shot's visible actions, facial expressions, shot scale, and camera movement using scene descriptions, dialogue, and character references. We attach character reference images to character profiles and frames from representative shots to scenes.

\subsection{Learning to Produce MMScript}
\label{sec:learning}

\begin{figure}[t]
\centering
\includegraphics[width=\linewidth]{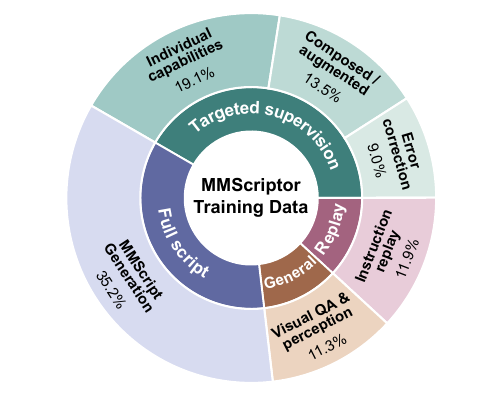}
\caption{\textbf{Training data composition.} Six components grouped by supervision objective.}
\label{fig:training_data}
\end{figure}

We develop MMScriptor by supervised fine-tuning on approximately 84K instruction--response pairs. Figure~\ref{fig:training_data} shows the training mixture; detailed statistics are provided in Appendix~\ref{app:training_data}.

\paragraph{Training data construction.}
We derive full-script and task-specific instruction--response pairs from pipeline outputs and source media. Full-script targets include narrative annotations and visual reference selections. Task-specific pairs target individual capabilities, compose related predictions such as speaker attribution and dialogue, or correct mismatched speakers, locations, and shot attributes. Some tasks use intermediate pipeline outputs or supplied temporal boundaries as context. We supplement these pairs with general visual question answering and perception data, and replay examples from earlier multimodal instruction datasets.

\paragraph{Training and inference.}
We fine-tune Seed-2.0-Lite~\citep{bytedanceseed2026seed20} using autoregressive cross-entropy over target responses. In our main evaluation, MMScriptor takes audiovisual evidence and a reference shot partition as input and predicts the structured script, including entity references, temporal intervals, and visual reference selections. The system extracts selected source images. Appendix~\ref{app:inference_prompts} provides the full inference prompt and output format.
\subsection{MMScriptBench}
\label{sec:mmscriptbench}
\label{sec:benchmark_construction}

\begin{figure}[t]
\centering
\includegraphics[width=\linewidth]{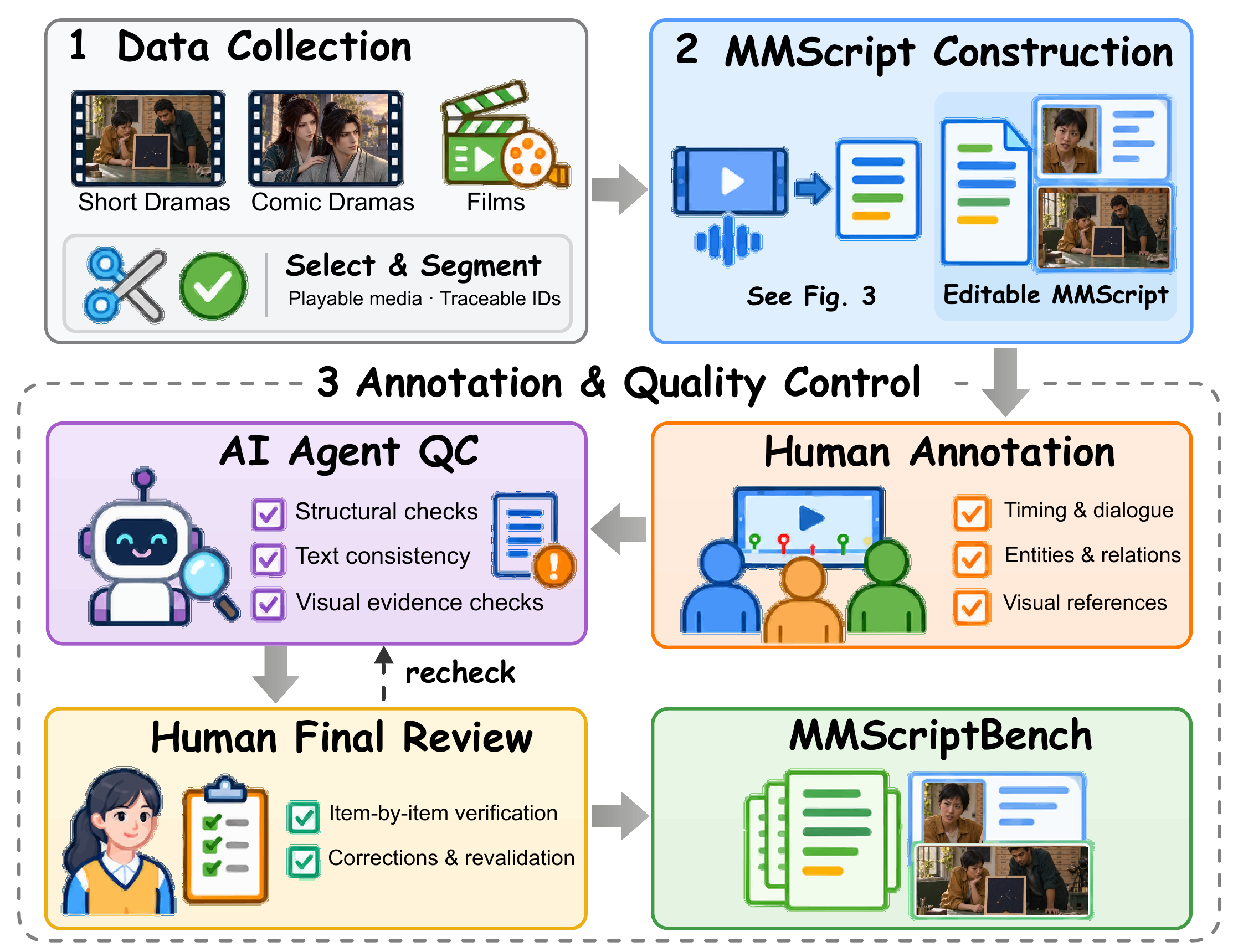}
\caption{\textbf{MMScriptBench Annotation Pipeline.} The pipeline for obtaining benchmark ground-truth answers and the quality-control procedures.}
\label{fig:annotation_pipeline}
\end{figure}

\begin{figure*}[t]
\centering
\includegraphics[width=\textwidth]{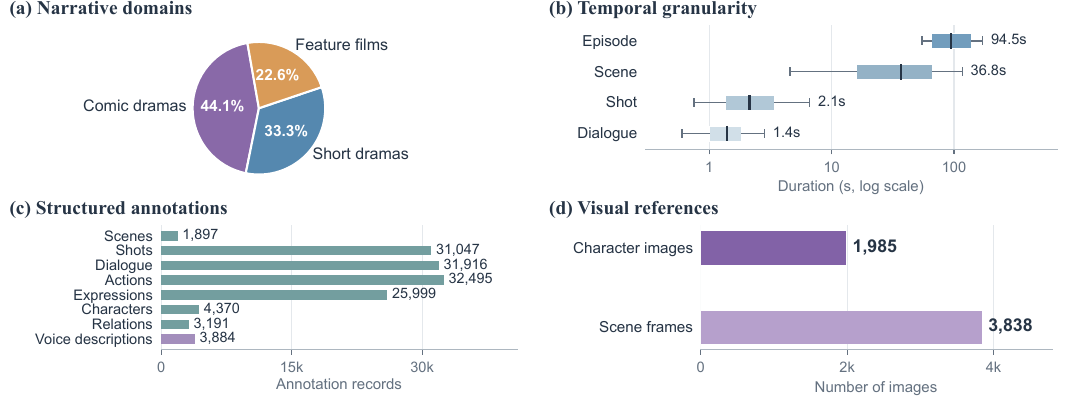}
\caption{\textbf{Statistics of MMScriptBench.}
(a) Instance distribution by domain.
(b) Temporal scales: medians, interquartile ranges, and 5th--95th percentiles.
(c) Structured annotations, including character-level descriptions of vocal characteristics.
(d) Character images and scene frames.}
\label{fig:bench_stats}
\end{figure*}

\paragraph{Video Collection.}
We collect short dramas, comic dramas, and feature films from internally curated videos, online sources, and a publicly available short-drama dataset~\citep{wang-etal-2025-long}. Each instance is a complete drama episode or a temporally bounded film segment. We retain playable videos with audiovisual evidence and preserve source identifiers and episode order for traceability and sequential evaluation.

\paragraph{Annotation Pipeline.}
Figure~\ref{fig:annotation_pipeline} summarizes our annotation workflow. The MMScript pipeline, instantiated with Gemini-2.5-Pro~\citep{gemini-team-2025-gemini25}, produces editable drafts. Annotators revise episode summaries, scene and shot boundaries, dialogue text and timing, speaker identities, speech types, emotions, character profiles, and relations against the source video. They verify vocal descriptions and select character images and scene frames, maintaining consistent character identifiers within each work.

\paragraph{Quality Control.}
Quality control combines automated validation with human review. Automated checks cover schema validity, annotation completeness, media availability, temporal bounds, and consistency of entity and media references. AI-assisted checks flag semantic inconsistencies for review. Reviewers assess description--video agreement, speaker attribution, character-image identity, and scene-frame representativeness. Revisions are recorded as auditable patches and revalidated.

\paragraph{Dataset Statistics.}
MMScriptBench comprises 849 instances from 10 works spanning 24.28 hours: 374 episodes from four comic dramas, 283 episodes from three short dramas, and 192 segments from three feature films. Figure~\ref{fig:bench_stats} summarizes the dataset.

\paragraph{Metrics.}
We evaluate predictions against human-annotated references using Content, Grounding, Media, and Overall. Content is a weighted aggregate of seven dimensions: Summary, Scene, Shot, Dialog, Place, Character-Text, and Relation. For character references and scene frames, grounding $g$ measures whether an image depicts the intended entity, while quality $q$ measures its usability as a visual reference. Their mean gives the media score, $m=(g+q)/2$. Grounding and Media each average the character-reference and scene-frame scores. We macro-average Content and Media across works, then compute $\mathrm{Overall}=\sqrt{\mathrm{Content}\times\mathrm{Media}}$. Open-ended judgments use Doubao-Seed-2.0-Lite~\citep{bytedanceseed2026seed20}. Matching rules, scoring rubrics, aggregation weights, and failure handling are detailed in Appendix~\ref{app:evaluation_details}.

\paragraph{Protocol.}
In the reference-shot setting, models receive shot boundaries from the benchmark annotations. Models organize the audiovisual evidence within this shared temporal structure into a coherent MMScript, predicting scene groupings, narrative content, and their grounding in the source video. When historical context is used, it is constructed from the model's own predictions on preceding episodes.

%% file: sections/04_experiments.tex
\begingroup
\raggedbottom
\section{Experiments}\label{sec:experiments}
\subsection{Experimental Setup}
We evaluate MMScriptor, nine direct-generation baselines, and the MMScript pipeline with Gemini 3.7 Flash~\citep{googledeepmind2026gemini37flash} and Seed-2.0-Lite~\citep{bytedanceseed2026seed20} on MMScriptBench. Both pipeline variants use the same components and configuration. The Seed-2.0-Lite and MMScriptor results in Table~\ref{tab:main_results} use current-episode frames and audio, together with textual records and visual references from each model's predictions on preceding episodes. Evaluation protocols are provided in Section~\ref{sec:mmscriptbench}, and run-specific settings in Appendix~\ref{app:full_diagnostics}.

\begin{table*}[t]
\input{tables/main_results}
\end{table*}

\begin{table*}[t]
\begin{minipage}[t]{0.485\textwidth}
\vspace{0pt}
\input{tables/content_diagnostic}
\end{minipage}\hfill
\begin{minipage}[t]{0.485\textwidth}
\vspace{0pt}
\input{tables/media_diagnostic}
\end{minipage}
\end{table*}

\subsection{Main Results on MMScriptBench}
MMScriptor ranks second among direct-generation models, improving Overall by 7.43 points over its Seed-2.0-Lite~\citep{bytedanceseed2026seed20} backbone (Table~\ref{tab:main_results}). Its largest Content gains are 30.11 points for dialogue and 11.31 points for shot descriptions (Table~\ref{tab:content_diagnostic}). It also achieves the highest character-reference Media score among direct-generation models, while scene-frame Media changes little (Table~\ref{tab:media_diagnostic}). These gains concentrate on fine-grained descriptions and character evidence. Its stronger character references but weaker scene references relative to Gemini 3.7 Flash identify scene-reference selection as a specific target for further improvement.

The construction pipeline benefits both backbones, with Overall gains of 7.98 points for Gemini 3.7 Flash~\citep{googledeepmind2026gemini37flash} and 15.17 points for Seed-2.0-Lite~\citep{bytedanceseed2026seed20} (Table~\ref{tab:main_results}). The larger gain for Seed narrows the gap between the two backbones from 10.83 to 3.64 points, suggesting that structured construction can partly compensate for weaker direct-generation performance. Scene-frame Media also improves by 8.16 points for Gemini 3.7 Flash and 17.94 points for Seed-2.0-Lite (Table~\ref{tab:grounding_media_breakdown}). The pipeline therefore improves a dimension where MMScriptor shows limited gains, providing a concrete direction for strengthening direct prediction.

\subsection{Downstream Video Generation}

\subsubsection{MMScript as Generation Conditions}
\label{sec:generation_condition}

We compare episode-level MMScript and OmniScript~\citep{pu2026omniscript} as video-generation conditions using 3,085 target clips of 4--15 seconds from MMScriptBench across six reconstruction tasks. A shared Gemini 3.1 Pro~\citep{googledeepmind2026gemini31pro} module converts each full episode script and target range into a prompt for Seedance 2.5~\citep{bytedanceseed2026seedance25}; the target clip is withheld from both models. We evaluate generation without and with reference media, using identical media and generation parameters for both methods. Model-judged pairwise preference, with randomized order and hidden system identities, is the primary metric, supplemented by single-video scores. The settings use different paired test sets (Table~\ref{tab:generation_condition}). Task categories and evaluation details are provided in Appendix~\ref{app:generation_condition_details}.

MMScript outperforms OmniScript~\citep{pu2026omniscript} in both settings, with the largest gaps in event, temporal, and task-specific fidelity (Tables~\ref{tab:generation_condition} and~\ref{tab:generation_condition_dimensions}). Reference media narrows the character and scene gaps while MMScript retains its advantage. On the 485 clips shared by both test sets, reference media improves single-video scores by 0.121 for MMScript and 0.228 for OmniScript~\citep{pu2026omniscript}, mainly in character and scene fidelity. The conclusion also holds on the fully timestamp-bracketed subset. The evaluation uses MMScript-assisted clip selection and includes only clips with both generated videos available.

\begin{table}[t]
\input{tables/generation_condition}
\end{table}

\begin{table}[t]
\input{tables/generation_condition_dimensions}
\end{table}

\subsubsection{MMScript as Training Supervision}
We fine-tune Wan2.1-VACE-1.3B~\citep{wan2025,jiang2025vace} with LoRA~\citep{hu2021lora}, using MMScript annotations generated by Gemini-2.5-Pro~\citep{gemini-team-2025-gemini25} to construct training prompts. We compare First-frame and Multimodal conditioning. Both use 40\% text-only samples; the remaining 60\% use the target video's first frame for First-frame, or reference images, control videos, and masks for Multimodal. We evaluate the pretrained baseline and both fine-tuned models on a fixed subset of VBench++ I2V~\citep{huang2024vbenchpp}, using the same input images, prompts, and first-frame conditioning. Each model generates 200 videos across 50 image--text conditions, with 49 frames per video at 15 FPS.

\begin{table}[t]
    \input{tables/training_supervision}
\end{table}

\begin{figure*}[t]
\input{figures/history_modalities/figure}
\end{figure*}

First-frame improves I2V Subject, Subject Consistency, and Imaging Quality over the Baseline (Table~\ref{tab:video_generation_results}). Multimodal achieves the best results in I2V Subject, Subject Consistency, and Motion Smoothness. Notably, all models exhibit only minor differences in Imaging Quality compared with the Baseline, whereas Multimodal shows a noticeable reduction in Dynamic Degree. Multimodal supervision yields higher subject-consistency and motion-smoothness scores, alongside lower Dynamic Degree.

\subsection{Ablation Studies}

\paragraph{History modality.}
To assess how past-episode narrative context and visual references contribute to current-episode understanding, we vary the history modality. Figure~\ref{fig:history_modalities} compares no history, text history, and multimodal history with current-episode frames and audio fixed. For MMScriptor, replacing text history with multimodal history improves Media by 36.83 points and Overall by 20.99, with only a 0.34-point Content gain. This disparity suggests that historical visual evidence primarily benefits reference selection, which is not captured by Content improvements alone. The benefit remains model-dependent. Qwen3-Omni~\citep{xu2025qwen3omni} performs best without history, with Overall dropping from 26.42 to 18.93 when multimodal history is added.

\paragraph{SFT supervision.}
Fine-tuning for MMScript needs to support both narrative content generation and visual-reference selection. Table~\ref{tab:ablation_training_supervision} compares the Seed-2.0-Lite~\citep{bytedanceseed2026seed20} backbone with Text-Script and Multimodal-Script supervision to examine how the supervision format affects these capabilities. In particular, Text-Script improves Content over the backbone but reduces Media and Overall. Relative to Text-Script, multimodal supervision improves Content by 2.32 points, Grounding by 19.28, and Media by 24.78, raising Overall from 41.88 to 55.77. This divergence supports explicitly supervising visual-reference selection alongside script generation when adapting models to multimodal outputs.

\par\medskip\noindent
\begin{minipage}{\linewidth}
\captionsetup{type=table}
\input{tables/ablation_training_supervision}
\end{minipage}
\par

\endgroup

%% file: tables/main_results.tex
\begingroup
\captionsetup{position=bottom}
  \centering

  \footnotesize
  \setlength{\tabcolsep}{4pt}
  \renewcommand{\arraystretch}{1.0}
  \begin{tabularx}{\linewidth}{>{\raggedright\arraybackslash}Xcccc}
    \toprule
    \textbf{Method} & \textbf{Content} & \textbf{Grounding} & \textbf{Media} & \textbf{Overall} \\
    \midrule
    \MMSPanel{5}{Direct-generation models}
    \MMSCategory{5}{Closed-Source Large Multimodal Models}
    Gemini 3.1 Pro~\citep{googledeepmind2026gemini31pro} & 48.53 & 56.77 & 57.19 & 52.68 \\
    Gemini 3.7 Flash~\citep{googledeepmind2026gemini37flash} & 53.76 & 65.02 & 65.11 & 59.17 \\
    GPT-5.4~\citep{openai2026gpt54} & 27.16 & 37.53 & 38.05 & 32.15 \\
    Seed-2.0-Pro~\citep{bytedanceseed2026seed20} & 45.46 & 62.08 & 62.63 & 53.36 \\
    Seed-2.0-Lite~\citep{bytedanceseed2026seed20} & 43.14 & 54.45 & 54.16 & 48.34 \\
    Qwen3.5-Omni~\citep{qwenteam2026qwen35omni} & 31.78 & 35.91 & 37.38 & 34.47 \\
    Qwen3.7-Max~\citep{alibabacloud2026qwen37max} & 34.63 & 43.53 & 43.98 & 39.03 \\
    \addlinespace[1pt]
    \MMSCategory{5}{Open-Source Large Multimodal Models}
    Qwen3-Omni-30B-A3B-Instruct~\citep{xu2025qwen3omni} & 17.96 & 17.43 & 19.95 & 18.93 \\
    Qwen3-VL-32B-Instruct~\citep{bai2025qwen3vl} & 29.69 & 44.52 & 46.00 & 36.95 \\
    \addlinespace[1pt]
    \MMSCategory{5}{Ours}
    \textbf{MMScriptor} & 51.37 & 54.77 & 60.54 & 55.77 \\
    \addlinespace[2pt]
    \midrule
    \MMSPanel{5}{Pipeline-based references}
    MMScript pipeline (Gemini 3.7 Flash)~\citep{googledeepmind2026gemini37flash} & 65.24 & 68.08 & 69.12 & 67.15 \\
    MMScript pipeline (Seed-2.0-Lite)~\citep{bytedanceseed2026seed20} & 62.09 & 63.43 & 64.97 & 63.51 \\
    \bottomrule
  \end{tabularx}

\caption{\textbf{Main results on MMScriptBench.} We compare direct-generation models with two configurations of the MMScript pipeline, one using Gemini 3.7 Flash~\citep{googledeepmind2026gemini37flash} and the other using Seed-2.0-Lite~\citep{bytedanceseed2026seed20}. All scores are reported on a 0--100 scale.}
\label{tab:main_results}
\par
\par\endgroup

%% file: tables/content_diagnostic.tex
\begingroup
\captionsetup{position=bottom}
  \centering

  \scriptsize
\setlength{\tabcolsep}{1.2pt}
\renewcommand{\arraystretch}{1.0}
\begin{tabularx}{\linewidth}{@{}>{\raggedright\arraybackslash}p{1.35cm}*{5}{>{\centering\arraybackslash}X}@{}}
\toprule
\textbf{Metric}
& \shortstack{\textbf{Gemini}\\\textbf{3.7}\\\parbox{1.1cm}{\centering\tiny\citep{googledeepmind2026gemini37flash}}}
& \shortstack{\textbf{GPT-5.4}\\\parbox{1.1cm}{\centering\tiny\citep{openai2026gpt54}}}
& \shortstack{\textbf{Qwen3}\\\textbf{Omni}\\\parbox{1.1cm}{\centering\tiny\citep{xu2025qwen3omni}}}
& \shortstack{\textbf{Seed}\\\textbf{2.0-L}\\\parbox{1.1cm}{\centering\tiny\citep{bytedanceseed2026seed20}}}
& \shortstack{\textbf{MM}\\\textbf{Scriptor}} \\
\midrule
Summary & 45.73 & 22.70 & 17.48 & 41.53 & 41.29 \\
Scene & 71.06 & 47.26 & 30.78 & 51.96 & 61.06 \\
Shot & 37.74 & 5.10 & 9.22 & 36.37 & 47.68 \\
Dialog & 61.18 & 16.51 & 15.01 & 34.54 & 64.65 \\
Place & 52.26 & 38.37 & 17.43 & 43.61 & 45.40 \\
\shortstack[l]{Character-\\Text} & 56.79 & 43.00 & 24.24 & 54.37 & 45.22 \\
Relation & 47.88 & 25.39 & 10.00 & 46.33 & 40.43 \\
\bottomrule
\end{tabularx}

\caption{\textbf{Content diagnostics.} Seven-dimensional content scores for five representative direct-generation models. Full results for all direct-generation models and the pipeline reference system are provided in Appendix~\ref{app:full_diagnostics}.}
\label{tab:content_diagnostic}
\par
\par\endgroup

%% file: tables/media_diagnostic.tex
\begingroup
\captionsetup{position=bottom}
\centering

\scriptsize
\setlength{\tabcolsep}{1.4pt}
\renewcommand{\arraystretch}{1.0}
\begin{tabularx}{\linewidth}{@{}>{\raggedright\arraybackslash}Xcccccc@{}}
\toprule
\multirow{2}{*}{\textbf{Method}} &
\multicolumn{3}{c}{\shortstack{\textbf{Character}\\\textbf{References}}} &
\multicolumn{3}{c}{\shortstack{\textbf{Scene}\\\textbf{Frames}}} \\
\cmidrule(lr){2-4}\cmidrule(lr){5-7}
& G & Q & M & G & Q & M \\
\midrule
Gemini 3.7~\citep{googledeepmind2026gemini37flash} & 66.63 & 66.25 & 66.44 & 63.40 & 64.17 & 63.79 \\
GPT-5.4~\citep{openai2026gpt54} & 34.56 & 34.40 & 34.48 & 40.51 & 42.70 & 41.61 \\
Qwen3-Omni~\citep{xu2025qwen3omni} & 15.49 & 17.10 & 16.29 & 19.36 & 27.87 & 23.62 \\
Seed-2.0-L~\citep{bytedanceseed2026seed20} & 64.31 & 61.48 & 62.90 & 44.58 & 46.27 & 45.43 \\
\textbf{MMScriptor} & 68.57 & 81.43 & 75.00 & 40.97 & 51.20 & 46.09 \\
\bottomrule
\end{tabularx}

\caption{\textbf{Grounding and media diagnostics.} Character-reference and scene-frame Grounding, Quality, and Media scores for the same five representative direct-generation models as Table~\ref{tab:content_diagnostic}. Full results are provided in Appendix~\ref{app:full_diagnostics}.}
\label{tab:media_diagnostic}
\par
\par\endgroup

%% file: tables/generation_condition.tex
\begingroup
\captionsetup{position=bottom}
  \centering

  \scriptsize
  \setlength{\tabcolsep}{2.2pt}
  \renewcommand{\arraystretch}{1.05}
  \resizebox{\columnwidth}{!}{
  \begin{tabular}{lrcc}
    \toprule
    \textbf{Setting}
    & \textbf{$N$}
    & \textbf{Overall M/O/Tie (\%)}
    & \textbf{Single M/O} \\
    \midrule
    No reference
    & 1,750 & 79.5 / 14.2 / 6.3 & 1.408 / 0.885 \\
    With reference
    & 793 & 72.9 / 19.8 / 7.3 & 1.505 / 1.135 \\
    \bottomrule
  \end{tabular}
  }

\caption{\textbf{Overall video-reconstruction results.}
  M/O/Tie denotes overall pairwise preference; Single M/O reports
  0--2 scores, where higher is better.}
\label{tab:generation_condition}
\par
\endgroup

%% file: tables/generation_condition_dimensions.tex
\begingroup
\captionsetup{position=bottom}
  \centering

  \scriptsize
  \setlength{\tabcolsep}{2.2pt}
  \renewcommand{\arraystretch}{1.05}
  \resizebox{\columnwidth}{!}{
  \begin{tabular}{lcc}
    \toprule
    \textbf{Dimension}
    & \textbf{No reference M/O/Tie (\%)}
    & \textbf{With reference M/O/Tie (\%)} \\
    \midrule
    Event
    & 69.0 / 7.0 / 24.0 & 63.4 / 12.0 / 24.6 \\
    Character
    & 40.9 / 11.6 / 47.5 & 31.1 / 12.2 / 56.6 \\
    Scene
    & 35.5 / 11.3 / 53.2 & 30.4 / 11.1 / 58.5 \\
    Temporal
    & 66.8 / 6.2 / 27.0 & 60.2 / 9.0 / 30.9 \\
    Audio
    & 28.6 / 5.5 / 65.9 & 26.6 / 6.9 / 66.5 \\
    Task-specific
    & 67.7 / 10.7 / 21.5 & 61.4 / 14.8 / 23.8 \\
    \bottomrule
  \end{tabular}
  }

\caption{\textbf{Pairwise preference by reconstruction-fidelity dimension.}
  Each cell reports MMScript win, OmniScript~\citep{pu2026omniscript} win, and tie percentages
  (M/O/Tie); values may not sum to exactly 100 due to rounding.}
\label{tab:generation_condition_dimensions}
\par
\endgroup

%% file: tables/training_supervision.tex
\begingroup
\captionsetup{position=bottom}
  \centering

  \scriptsize
  \setlength{\tabcolsep}{2.2pt}
  \renewcommand{\arraystretch}{1.05}
  \resizebox{\columnwidth}{!}{
  \begin{tabular}{lccccc}
    \toprule
    \textbf{Model}
    & \textbf{I2V-S}
    & \textbf{Subj-C}
    & \textbf{Mot-S}
    & \textbf{Dyn}
    & \textbf{Img-Q} \\
    \midrule
    \shortstack[l]{Wan2.1-VACE-1.3B}
    & 0.9742 & 0.9430 & 0.9811 & 0.560 & 0.6662 \\
    First-frame
    & 0.9754 & 0.9452 & 0.9806 & 0.560 & \textbf{0.6696} \\
    Multimodal
    & \textbf{0.9778} & \textbf{0.9481} & \textbf{0.9847} & 0.480 & 0.6636 \\
    \bottomrule
  \end{tabular}
  }

\caption{\textbf{VBench++ results for downstream video generation.}
  Metrics are I2V Subject (I2V-S), Subject Consistency (Subj-C),
  Motion Smoothness (Mot-S), Dynamic Degree (Dyn), and
  Imaging Quality (Img-Q).}
\label{tab:video_generation_results}
\par
\endgroup

%% file: figures/history_modalities/figure.tex
\centering
\includegraphics[width=\textwidth]{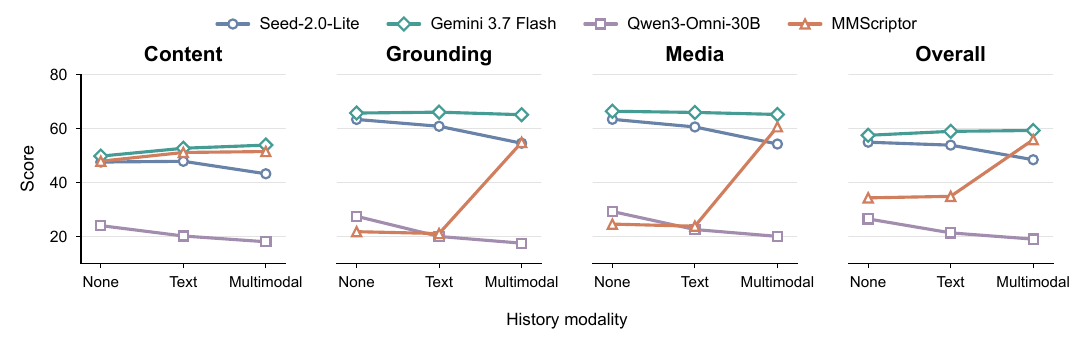}
\caption{\textbf{Ablation of past-episode history.} Current-episode frames and audio are fixed across conditions. None, Text, and Multimodal denote no history, text history, and multimodal history from preceding episodes. The four panels use the same metric definitions as the main results.}
\label{fig:history_modalities}

%% file: tables/ablation_training_supervision.tex
\begingroup
\captionsetup{position=bottom}
\centering

\footnotesize
\setlength{\tabcolsep}{1.5pt}
\renewcommand{\arraystretch}{1.0}
\begin{tabularx}{\linewidth}{@{}>{\raggedright\arraybackslash}Xcccc@{}}
\toprule
\shortstack[l]{SFT\\Supervision} & Content & Grounding & Media & Overall \\
\midrule
None & 43.14 & 54.45 & 54.16 & 48.34 \\
Text-Script & 49.05 & 35.49 & 35.76 & 41.88 \\
Multimodal-Script & 51.37 & 54.77 & 60.54 & 55.77 \\
\bottomrule
\end{tabularx}

\caption{Ablation of supervised fine-tuning (SFT) supervision. None denotes the Seed-2.0-Lite~\citep{bytedanceseed2026seed20} base model; Multimodal-Script denotes MMScriptor. Overall is $\sqrt{\mathrm{Content}\times\mathrm{Media}}$.}
\label{tab:ablation_training_supervision}
\par\endgroup

%% file: sections/05_conclusion.tex
\section{Conclusion}
We introduce Video-to-Multimodal-Script, a narrative video
understanding task that jointly recovers structured descriptions,
visual references, and their associations. We provide MMScriptBench,
a construction pipeline, and MMScriptor for direct multimodal-script
prediction. Experiments establish competitive script-generation
performance and support the use of MMScript as both generation
conditions and training supervision. The explicit links between
narrative descriptions and source images make MMScript a useful
representation for inspecting video understanding outputs and
supporting downstream video generation.

%% file: sections/06_limitations.tex
\section*{Limitations}
MMScriptBench comprises ten works, so its domain coverage remains limited. MMScriptor's main evaluation uses reference shot partitions, and its robustness to automatically detected boundaries requires further study. Semantic and visual-reference scores depend on automated judges and may be sensitive to their errors. Downstream reconstruction is evaluated on successfully generated pairs and uses target clips selected with assistance from MMScript, which may favor events that its annotations describe clearly.

%% file: sections/07_acknowledgments.tex
\section*{Acknowledgments}
We used AI tools to assist with literature search, manuscript drafting and revision, LaTeX formatting, and code development. AI image-generation tools assisted with drafting and revising illustrative figures. The models used for script construction, prediction, evaluation, and video generation are identified in Sections~\ref{sec:mmscript} and~\ref{sec:experiments} and the appendix. The authors are responsible for the scientific claims, experimental results, citations, and final manuscript.

%% file: appendix/full_diagnostics.tex
\section{Full Diagnostic Results}
\label{app:full_diagnostics}

\paragraph{Evaluation configuration.}
The two pipeline references use Gemini 3.7 Flash~\citep{googledeepmind2026gemini37flash} and Seed-2.0-Lite~\citep{bytedanceseed2026seed20}.

The main results table compares direct-generation models and reports pipeline-based reference systems. The compact diagnostic tables in the main paper highlight content and media differences among representative direct-generation models. Tables~\ref{tab:content_breakdown} and~\ref{tab:grounding_media_breakdown} report the full breakdowns for all direct-generation models and the pipeline reference systems.

\par\medskip\begingroup\captionsetup{type=table}
\input{tables/content_breakdown}
\endgroup

\par\bigskip\begingroup\captionsetup{type=table}
\input{tables/grounding_media_breakdown}
\endgroup

%% file: tables/content_breakdown.tex
\begingroup
\captionsetup{position=bottom}
  \centering

  \footnotesize
  \setlength{\tabcolsep}{2.5pt}
  \renewcommand{\arraystretch}{1.0}
  \begin{tabularx}{\linewidth}{>{\raggedright\arraybackslash}Xccccccc}
    \toprule
    \textbf{Method} & \textbf{Summary} & \textbf{Scene} & \textbf{Shot} & \textbf{Dialog} & \textbf{Place} & \shortstack{\textbf{Character-}\\\textbf{Text}} & \textbf{Relation} \\
    \midrule
    \MMSPanel{8}{Direct-generation models}
    \MMSCategory{8}{Closed-Source Large Multimodal Models}
    Gemini 3.1 Pro~\citep{googledeepmind2026gemini31pro} & 39.93 & 65.64 & 37.12 & 59.19 & 43.68 & 46.34 & 38.50 \\
    Gemini 3.7 Flash~\citep{googledeepmind2026gemini37flash} & 45.73 & 71.06 & 37.74 & 61.18 & 52.26 & 56.79 & 47.88 \\
    GPT-5.4~\citep{openai2026gpt54} & 22.70 & 47.26 & 5.10 & 16.51 & 38.37 & 43.00 & 25.39 \\
    Seed-2.0-Pro~\citep{bytedanceseed2026seed20} & 41.41 & 67.43 & 13.64 & 51.12 & 55.49 & 51.93 & 42.73 \\
    Seed-2.0-Lite~\citep{bytedanceseed2026seed20} & 41.53 & 51.96 & 36.37 & 34.54 & 43.61 & 54.37 & 46.33 \\
    Qwen3.5-Omni~\citep{qwenteam2026qwen35omni} & 29.68 & 50.05 & 8.15 & 34.73 & 35.01 & 39.13 & 32.12 \\
    Qwen3.7-Max~\citep{alibabacloud2026qwen37max} & 31.89 & 49.01 & 23.68 & 27.49 & 32.56 & 46.35 & 40.43 \\
    \addlinespace[1pt]
    \MMSCategory{8}{Open-Source Large Multimodal Models}
    Qwen3-Omni-30B-A3B-Instruct~\citep{xu2025qwen3omni} & 17.48 & 30.78 & 9.22 & 15.01 & 17.43 & 24.24 & 10.00 \\
    Qwen3-VL-32B-Instruct~\citep{bai2025qwen3vl} & 22.09 & 51.90 & 13.03 & 26.57 & 39.22 & 32.60 & 19.98 \\
    \addlinespace[1pt]
    \MMSCategory{8}{Ours}
    \textbf{MMScriptor} & 41.29 & 61.06 & 47.68 & 64.65 & 45.40 & 45.22 & 40.43 \\
    \addlinespace[2pt]
    \midrule
    \MMSPanel{8}{Pipeline-based references}
    MMScript pipeline (Gemini 3.7 Flash)~\citep{googledeepmind2026gemini37flash} & 49.38 & 75.04 & 66.38 & 76.96 & 57.74 & 63.65 & 43.44 \\
    MMScript pipeline (Seed-2.0-Lite)~\citep{bytedanceseed2026seed20} & 45.25 & 70.93 & 61.37 & 73.69 & 56.43 & 60.24 & 48.31 \\
    \bottomrule
  \end{tabularx}

\caption{\textbf{Content breakdown.} Results for the seven content dimensions. The direct-generation models and pipeline reference systems follow the order in the main results table.}
\label{tab:content_breakdown}
\par
\par\endgroup

%% file: tables/grounding_media_breakdown.tex
\begingroup
\captionsetup{position=bottom}
  \centering

  \footnotesize
  \setlength{\tabcolsep}{3pt}
  \renewcommand{\arraystretch}{1.0}
  \begin{tabularx}{\linewidth}{>{\raggedright\arraybackslash}Xcccccc}
    \toprule
    \multirow{2}{*}{\textbf{Method}} & \multicolumn{3}{c}{\textbf{Character References}} & \multicolumn{3}{c}{\textbf{Scene Frames}} \\
    \cmidrule(lr){2-4}\cmidrule(lr){5-7}
     & \textbf{Grounding} & \textbf{Quality} & \textbf{Media} & \textbf{Grounding} & \textbf{Quality} & \textbf{Media} \\
    \midrule
    \MMSPanel{7}{Direct-generation models}
    \MMSCategory{7}{Closed-Source Large Multimodal Models}
    Gemini 3.1 Pro~\citep{googledeepmind2026gemini31pro} & 57.84 & 56.68 & 57.26 & 55.69 & 58.54 & 57.12 \\
    Gemini 3.7 Flash~\citep{googledeepmind2026gemini37flash} & 66.63 & 66.25 & 66.44 & 63.40 & 64.17 & 63.79 \\
    GPT-5.4~\citep{openai2026gpt54} & 34.56 & 34.40 & 34.48 & 40.51 & 42.70 & 41.61 \\
    Seed-2.0-Pro~\citep{bytedanceseed2026seed20} & 65.10 & 67.07 & 66.08 & 59.07 & 59.31 & 59.19 \\
    Seed-2.0-Lite~\citep{bytedanceseed2026seed20} & 64.31 & 61.48 & 62.90 & 44.58 & 46.27 & 45.43 \\
    Qwen3.5-Omni~\citep{qwenteam2026qwen35omni} & 32.77 & 35.14 & 33.95 & 39.04 & 42.57 & 40.81 \\
    Qwen3.7-Max~\citep{alibabacloud2026qwen37max} & 47.18 & 46.05 & 46.61 & 39.88 & 42.83 & 41.35 \\
    \addlinespace[1pt]
    \MMSCategory{7}{Open-Source Large Multimodal Models}
    Qwen3-Omni-30B-A3B-Instruct~\citep{xu2025qwen3omni} & 15.49 & 17.10 & 16.29 & 19.36 & 27.87 & 23.62 \\
    Qwen3-VL-32B-Instruct~\citep{bai2025qwen3vl} & 44.33 & 45.71 & 45.02 & 44.71 & 49.22 & 46.97 \\
    \addlinespace[1pt]
    \MMSCategory{7}{Ours}
    \textbf{MMScriptor} & 68.57 & 81.43 & 75.00 & 40.97 & 51.20 & 46.09 \\
    \addlinespace[2pt]
    \midrule
    \MMSPanel{7}{Pipeline-based references}
    MMScript pipeline (Gemini 3.7 Flash)~\citep{googledeepmind2026gemini37flash} & 64.96 & 67.63 & 66.30 & 71.20 & 72.70 & 71.95 \\
    MMScript pipeline (Seed-2.0-Lite)~\citep{bytedanceseed2026seed20} & 65.96 & 67.18 & 66.57 & 60.90 & 65.85 & 63.37 \\
    \bottomrule
  \end{tabularx}

\caption{\textbf{Grounding and media breakdown.} Grounding, Quality, and Media for character references and scene frames. The direct-generation models and pipeline reference systems follow the order in the main results table.}
\label{tab:grounding_media_breakdown}
\par
\par\endgroup

%% file: appendix/training_data.tex
\section{Training Data Composition and Statistics}
\label{app:training_data}

\begin{figure*}[!tp]
\centering
\includegraphics[width=\textwidth]{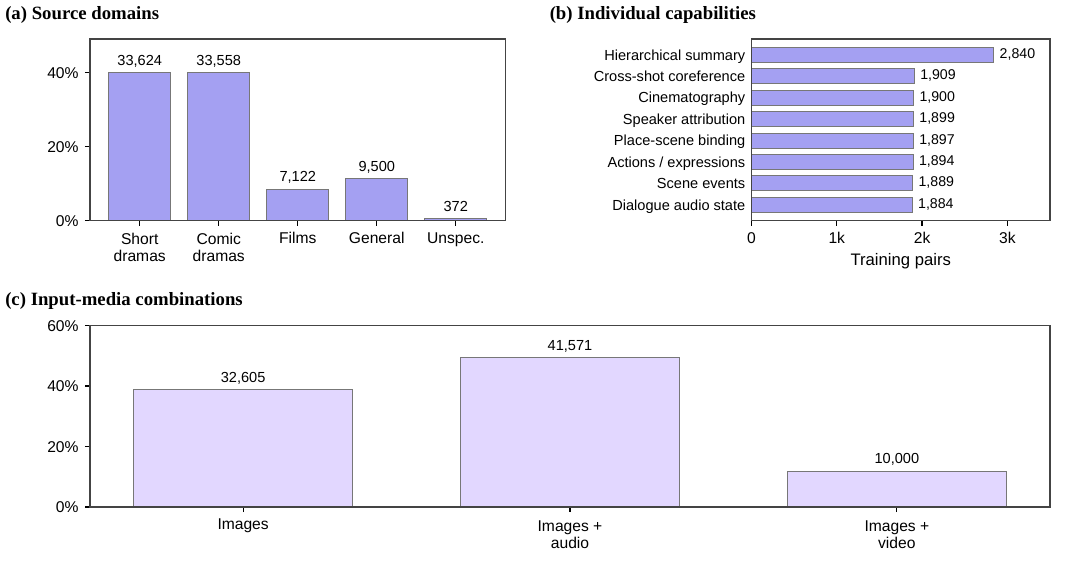}
\caption{\textbf{Additional training-data statistics.} Counts refer to instruction--response pairs in the training split. (a) Domain distribution; Unspec. denotes 372 pairs without a domain label. (b) Individual-capability tasks. (c) Media combinations in the actual model inputs; image inputs include sampled video frames.}
\label{fig:training_data_details}
\end{figure*}

The release used to train MMScriptor contains 87,948 instruction--response pairs: 84,176 for training and 3,772 for validation. Table~\ref{tab:training_composition} reports mutually exclusive supervision groups. Figure~\ref{fig:training_data_details} summarizes domains, individual-capability tasks, and input-media combinations.

\par\noindent
\begin{minipage}{\linewidth}
\captionsetup{type=table}

\footnotesize
\setlength{\tabcolsep}{3pt}
\renewcommand{\arraystretch}{1.06}
\input{figures/training_statistics/composition_counts.tex}
\par
\caption{\textbf{Supervision counts.} Each pair belongs to one group; the validation split is reported separately.}
\label{tab:training_composition}
\end{minipage}
\par

\paragraph{Supervision groups.}
Full-script examples supervise complete MMScript outputs. Individual-capability tasks cover scene interpretation, dialogue audio state, speaker attribution, cross-shot coreference, actions and expressions, cinematography, place--scene binding, and hierarchical summaries. Composed and augmented tasks combine related predictions or condition summaries on supplied temporal boundaries. Consistency-correction tasks repair speaker--character mappings, place assignments, or shot descriptions. General visual-understanding examples cover visual question answering and perception, while instruction replay retains examples from earlier multimodal instruction data.

\paragraph{General visual-understanding data.}
We supplement script-related supervision with external visual
question-answering and perception data covering charts, documents,
scene text, diagrams, and natural images. This subset contains
9,500 training pairs (11.3\% of the training split) and
500 validation pairs.

\paragraph{Counting protocol.}
We count every training and validation row once and verify its hash against the corresponding release manifest. The two splits have disjoint sample identifiers. Supervision groups follow the task codes assigned to each pair. Domain counts describe training pairs, including derived tasks from the same source video. Input-media combinations are read from the serialized model inputs and are mutually exclusive.

%% file: figures/training_statistics/composition_counts.tex
\begin{tabularx}{\linewidth}{@{}Xrr@{}}
\toprule
Supervision group & Train & Validation \\
\midrule
Full-script generation & 29,625 & 1,392 \\
Individual capabilities & 16,112 & 864 \\
Composed / augmented tasks & 11,326 & 629 \\
Consistency correction & 7,613 & 387 \\
General visual understanding & 9,500 & 500 \\
Instruction replay & 10,000 & 0 \\
\midrule
Total & 84,176 & 3,772 \\
\bottomrule
\end{tabularx}

%% file: appendix/extended_related_work.tex
\section{Extended Related Work}
\label{app:extended_related_work}

\subsection{Video-to-Script Generation and Evaluation}

\paragraph{Characters, dialogue, and long-range context.}
Character-centric descriptions address recurring identities, plot-relevant actions, and the association between characters and dialogue. AutoAD II and MICap focus on identity-aware movie descriptions, while StoryTeller, FocusedAD, and DiaDem examine global character identification, contextual narration, and dialogue fidelity~\citep{han2023autoadii,raajesh2024micap,he2024storyteller,ye2025focusedad,chen2026diadem}. Long-video systems additionally use hierarchical aggregation, global character context, or structured event and entity memory to connect observations across clips~\citep{lin2023mmvid,mahon2024screenwriter,he2024storyteller,fan2024videoagent,islam2024videorecap}.

\paragraph{Benchmark coverage.}
Existing benchmarks evaluate complementary aspects of these outputs. OmniScript's V2S benchmark~\citep{pu2026omniscript} separates field-level semantic accuracy from temporal localization, while OmniDCBench~\citep{yao2026timechatcaptioner} evaluates temporally aligned descriptive coverage using SodaM. MICap's iSPICE~\citep{raajesh2024micap} evaluates identity-related semantic tuples, DiaDemBench~\citep{chen2026diadem} emphasizes speaker attribution and utterance transcription, and LongVALE~\citep{geng2025longvale} provides temporally bounded, relation-aware audiovisual event annotations. StoryQA~\citep{he2024storyteller} assesses descriptions through story-level questions, while SeriesBench~\citep{zhang2025seriesbench} examines plot understanding and character relationships across episodes. These evaluation perspectives inform the joint assessment of script content, temporal--identity grounding, and associated media.

\subsection{Narrative Generation Conditions and Data}

\paragraph{Structured generation conditions.}
Script-a-Video~\citep{tencent2026scriptavideo} compares structured scripts with paragraph prompts on the same generative backbone, reporting improvements in human-rated identity consistency, audiovisual alignment, and multi-shot controllability. CineCrew~\citep{chen2026cinecrew} organizes shot directives, asset references, and continuity constraints through FilmDSL; its ablation replaces this intermediate representation with direct prompt decomposition and reports reduced narrative coherence and clarity of depicted story events. These experiments provide evidence for the value of explicit narrative specifications as generation conditions.

\paragraph{Reference assets and visual memory.}
Complementary approaches supply concrete visual context alongside textual descriptions~\citep{zhao2024moviedreamer,zhang2025storymem,an2025onestory}. StoryMem~\citep{zhang2025storymem} selects keyframes from previously generated shots and retains both long-range anchors and recent context; its ablations examine semantic selection, image-quality filtering, and memory retention.
OneStory~\citep{an2025onestory} similarly examines selection and compression of historical visual context.
UnityShots~\citep{huang2026unityshots} combines cross-shot visual memory with reference speaker audio, connecting visual continuity and vocal identity in multi-shot audiovisual generation.

\paragraph{Multimodal generation datasets.}\mbox{}\\
MovieBench~\citep{wu2025moviebench} associates movie-, scene-, and shot-level annotations with character portraits and voice samples, supporting identity-conditioned video and character-specific speech generation. AnimeShooter~\citep{qiu2025animeshooter} pairs story- and shot-level annotations with character reference images and consecutive animation shots; its audio subset additionally contains synchronized audio, descriptions, and sound-source annotations. These datasets illustrate how narrative structure and media references can be organized into paired generation data.

%% file: appendix/evaluation_details.tex
\section{Evaluation Details}
\label{app:evaluation_details}

\subsection{Common scoring procedure}

Evaluation is performed after normalizing the reference and prediction to the
same episode schema. Episodes are matched by video identifier whenever one is
available. Episode indices are used only when one side lacks an identifier.
Internal character identifiers are local to each script and are never used to
match a prediction to the reference.

Temporal elements are paired greedily by time intersection over union. Entity
mentions first use exact names and aliases, followed by a semantic identity
judge when the strings differ. Exact structured matches are scored locally.
Open-ended comparisons are sent to
Doubao-Seed-2.0-Lite~\citep{bytedanceseed2026seed20} as the evaluator. For an
event-based field, the evaluator assigns a score to each reference event from
the recall view and to each predicted event from the precision view. If their
respective means are $\bar r$ and $\bar p$, the field score is
\begin{equation}
S_{\mathrm{event}}
= \frac{2\bar p\bar r}{\bar p+\bar r}.
\label{eq:event_soft_f1}
\end{equation}
For sets of descriptions or entities, matched pairs receive soft scores
$s_{ij}\in[0,1]$. These scores act as fractional true positives when computing
precision, recall, and F1.

Shot, place, and character scores also account for unmatched elements. Let
$Z_{\mathrm{gt}}$ and $Z_{\mathrm{pred}}$ denote the total evaluation mass on
the two sides. This mass is the number of applicable items for shots and
locations, and the sum of role weights for characters. Writing $a_i$ for the
mass of reference item $i$ (one for shots and locations, the role weight for
characters), the coverage score over a set of accepted matches $\mathcal{M}$ is
\begin{equation}
S_{\mathrm{cov}}
= \frac{\sum_{(i,j)\in\mathcal{M}} a_i s_{ij}}
        {\max(Z_{\mathrm{gt}},Z_{\mathrm{pred}})}.
\label{eq:coverage_score}
\end{equation}
Thus a missing reference item and an extra prediction both contribute zero
through the denominator. A reference field that is not annotated is treated
as not applicable and does not enter the average.

\subsection{Content dimensions}

\paragraph{Episode summary.}
The summary is evaluated with the event score in
Eq.~\ref{eq:event_soft_f1}. The recall view checks whether the prediction
covers each reference event. The precision view checks whether each predicted
event is supported by the reference. An absent prediction receives zero when
the reference contains a summary.

\paragraph{Scenes.}
Scenes are matched by temporal IoU, with $0.5$ as the acceptance threshold.
Segmentation precision is weighted by predicted scene duration, and recall by reference scene duration. Their harmonic mean gives the segmentation
score. Scene captions use event-based semantic scoring on accepted pairs and
are weighted by reference duration. A reference scene with no accepted match
contributes zero to caption coverage. The scene dimension is the mean of
segmentation and caption scores when both are applicable.

\paragraph{Shots.}
Shots are matched within paired scenes. The scene and shot IoU thresholds are
both $0.3$. Each matched pair is assessed for shot type and camera movement,
caption consistency, visible characters, actions, and expressions. Shot type
and movement use exact normalized agreement. Character sets use soft F1 after
identity matching. Captions receive a semantic consistency score, while
actions and expressions are paired by actor and description before soft F1 is
computed. The applicable fields are averaged for each shot, and
Eq.~\ref{eq:coverage_score} aggregates the episode.

\paragraph{Dialogue.}
Dialogue alignment allows one-to-many and many-to-one matches because systems
often split the same utterance differently. Turns are merged when their
temporal overlap exceeds $0.5$, or when it exceeds $0.25$ and the concatenated
texts agree after punctuation is removed. Speaker and content are scored on
the merged groups. Speaker names are expanded with the aliases listed in each
script, then compared by identity. Speaker scores are weighted by the
reference character role. Content uses semantic agreement.

Emotion remains attached to the original turns inside each merged group.
Common labels are normalized to a closed set; labels outside that mapping and
cross-category pairs are compared semantically. Recall and precision are
formed by bidirectional best matching over the original labels. Voice source
is read from the same dialogue field and normalized to the supported
categories, including on-screen speech, off-screen speech, narration, inner
speech, device audio, system audio, and group speech. A missing predicted
source scores zero when the reference is labeled. Reference turns without a
source label are excluded. The dialogue score is the mean of speaker,
content, emotion, and voice-source scores that apply to the episode.

\paragraph{Locations.}
Location records inherit scene alignment with a $0.3$ IoU threshold. A paired
record is evaluated for its name and aliases, textual description, story
time, and representative frames. Name comparison accepts aliases, functional
descriptions, and reasonable differences in specificity when they refer to
the same place. Story time combines agreement on normalized time categories
with semantic agreement on the free-form description. The frame component is
described in Section~\ref{app:media_evaluation}. Field scores are averaged
within a matched location and aggregated by scene coverage.

\paragraph{Characters.}
Character matching begins by pairing characters whose name and alias sets
overlap, giving priority to equal primary names. Remaining characters are
paired by an identity judge using names,
aliases, gender, age, and narrative information. A pair is retained when its
identity score is at least $0.5$. Local character identifiers do not
participate in this decision. A matched character is evaluated for name,
gender, age, voice tone, narrative information, and reference images.
Names and narrative information use semantic comparison when exact matching
is insufficient. Gender and age use normalized agreement, and voice
descriptions are mapped to a closed set.

Character coverage is weighted by importance in the reference. Lead,
supporting, and background characters receive weights $1.0$, $0.6$, and
$0.3$. A missing reference character keeps its reference weight and scores
zero. An unmatched predicted character is counted with the background weight.
The prediction is not required to provide role labels.

\paragraph{Relations.}
Each relation is represented as a subject, relation, and object triple. The
subject and object names are expanded with aliases from the corresponding
character table. Relations whose endpoints cannot be resolved as definite
characters are excluded. The remaining triples are paired by entity identity
and relation semantics. The mean of these two pair scores supplies the soft
true-positive count used for relation F1.

\subsection{Visual-reference evaluation}
\label{app:media_evaluation}

Character images and location frames are evaluated only after their entities
have been aligned. The evaluator receives the images together with the
corresponding names, aliases, and textual descriptions. It must first locate
the designated target in each image group. This prevents a prominent person
or a matching caption from being mistaken for evidence that the reference was
assigned correctly.

For a character image, grounding is one when the predicted target is the same
person as the reference target. Quality is the mean of target visibility,
image clarity, and freedom from occlusion. If the target cannot be located,
grounding is zero. For a location frame, grounding records whether the image
shows the same place. The decision uses the environment, architecture,
spatial layout, fixed furnishings, and landmarks. People, subtitles, actions,
and clothing are ignored. Location quality averages scene
representativeness and visual clarity.

Let $g$ denote grounding and $q$ denote quality. The reported media score is
\begin{equation}
S_{\mathrm{media}}=\lambda g+(1-\lambda)q,
\qquad \lambda=0.5.
\label{eq:media_score_appendix}
\end{equation}
Character-Text and Place combine textual-field scores with reference-image
assessments. The visual-reference diagnostics report Grounding, Quality,
and Media separately. Grounding, quality, and media are retained as separate outputs so
that identity errors can be distinguished from poor image selection.

\subsection{Aggregation and validity}

Each dimension is first averaged over the valid episodes of a work. The
per-work Content score is
\begin{equation}
S_{\mathrm{content}}
=\frac{\sum_{d\in\mathcal{A}} w_d S_d}
       {\sum_{d\in\mathcal{A}} w_d},
\label{eq:content_score_appendix}
\end{equation}
where $\mathcal{A}$ contains the dimensions annotated in the reference. In the
order summary, scene, shot, dialogue, location, character, and relation, the
weights are $(0.10,0.15,0.20,0.20,0.15,0.15,0.05)$. Benchmark results are
macro-averaged across works so that a work with more episodes does not
dominate the final score. Grounding and Media each average the
character-reference and scene-frame diagnostics with equal weight.
We first macro-average Content and Media across works, then compute
$\mathrm{Overall}=\sqrt{\mathrm{Content}\times\mathrm{Media}}$
from these aggregates before rounding.
Tables~\ref{tab:main_results} and~\ref{tab:ablation_training_supervision},
and Figure~\ref{fig:history_modalities}, use this order of aggregation.

A missing prediction for an otherwise valid episode receives zero through
the normal coverage rules. If generation explicitly fails and leaves no
scorable script, the episode is recorded as skipped and is not included in
the score. Every applicable field must produce a finite value in $[0,1]$.
Evaluator calls and structured parsing are attempted up to three times. A
remaining call, parse, or completeness failure stops the run instead of
substituting a rule-based score.

\subsection{Video reconstruction evaluation}
\label{app:generation_condition_details}

The six reconstruction tasks are single-character performance, character interaction, character--object interaction, scene environment, camera/editing, and scene transition. Reference media comprise character images, scene frames, voices, and music. Single-video evaluation uses the same paired clips as preference evaluation and the dimensions in Table~\ref{tab:generation_condition_dimensions}. Task-specific fidelity is assessed according to each clip's category. The fully timestamp-bracketed subset requires OmniScript~\citep{pu2026omniscript} timestamps at or before the target start and at or after the target end.

%% file: appendix/implementation_details.tex
\section{Training and Inference Details}
\label{app:implementation_details}

\paragraph{MMScriptor training.}
MMScriptor is fine-tuned from Seed-2.0-Lite~\citep{bytedanceseed2026seed20}
on the instruction--response pairs described in
Appendix~\ref{app:training_data}. The inputs combine task instructions
with the available visual, audio, and narrative context. Full-script
responses contain the narrative structure and visual-reference
selections; task-specific responses supervise individual fields,
combinations of fields, or corrections to an inconsistent script.
Training uses autoregressive cross-entropy over the target response.
The same structured output connects textual descriptions to the source
images selected at inference time.

\paragraph{Direct prediction.}
In the reference-shot setting, MMScriptor receives current-episode
audiovisual evidence and the supplied shot partition. It predicts scene
groupings, shot descriptions, dialogue, character profiles, relations,
and visual-reference selections. The selected references are resolved
to images from the source video. Historical context, when included,
comes from the model's predictions on preceding episodes of the same
work. The history ablation changes the historical input while retaining
the current-episode frames and audio.

\paragraph{Pipeline inference.}
The pipeline separates scene interpretation from shot description.
It first prepares shot boundaries, timestamped frames, audio, and
available ASR and OCR evidence. Current face observations are matched
to character records, and place cues retrieve relevant location
records. The scene-generation stage receives these visual references
with their descriptions and preceding narrative context. Its output
provides the episode synopsis, scene organization, and
speaker-attributed dialogue. The shot-generation stage uses this
context to describe visible actions, expressions, shot scale, and
camera motion. Entity records and narrative context are updated after
the episode for subsequent processing.

%% file: appendix/human_annotation.tex
\section{Human Annotation Protocol}
\label{app:human_annotation}

\begin{figure*}[t]
\centering
\includegraphics[width=\textwidth]{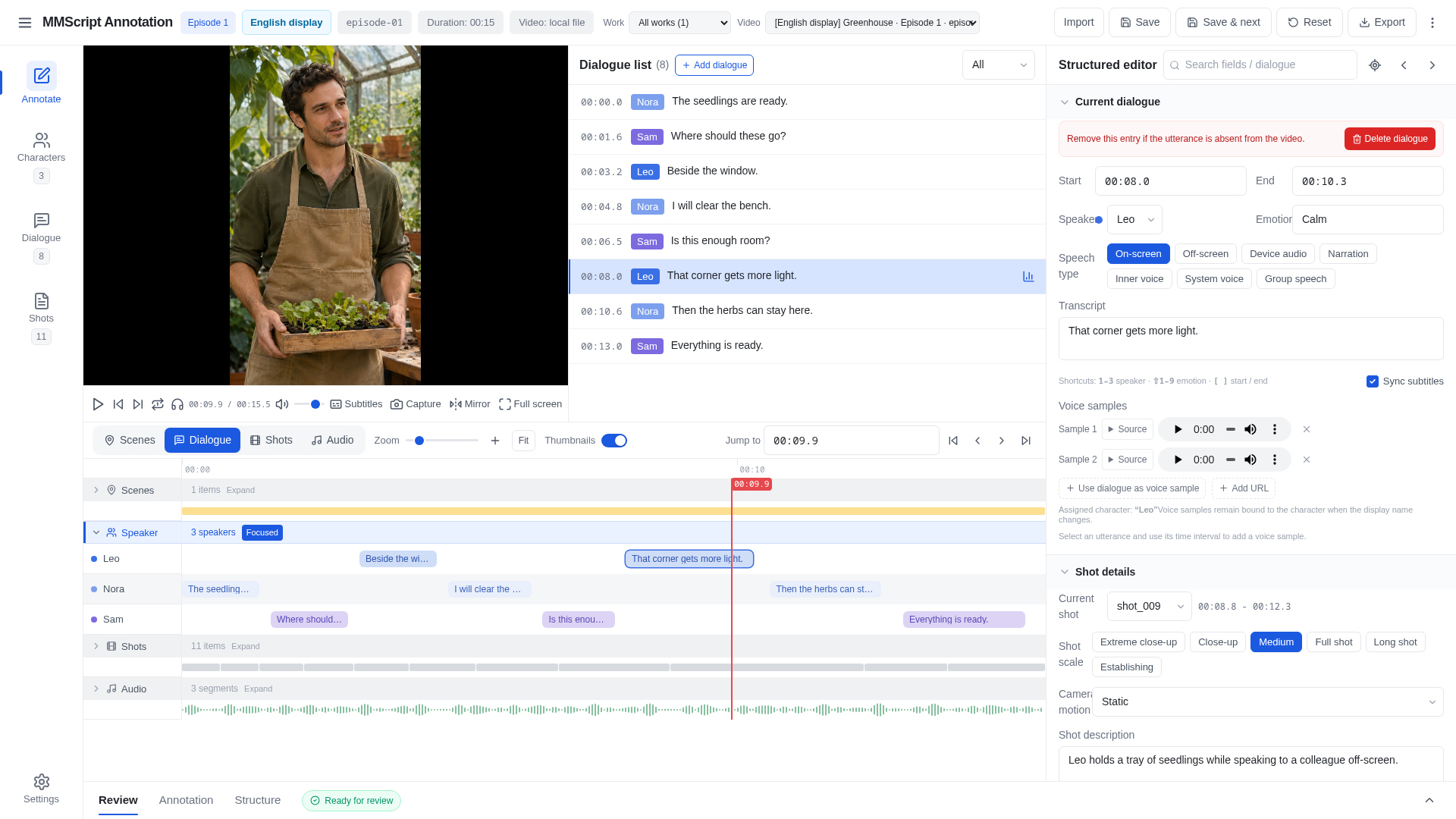}
\caption{\textbf{Annotation interface.} The workspace combines the
source video, a dialogue list, structured field editing, and aligned
scene, speaker, shot, and audio tracks. Interface labels and annotation
text are translated into English for display.}
\label{fig:annotation_interface}
\end{figure*}

\subsection{Annotators and Review}
The authors defined the annotation scope, developed the annotation
interface, and trained the annotators. External annotators corrected
and completed the initial script annotations. Internal staff and the
authors collected the returned annotations and performed the final
manual quality checks against the source videos. All annotators
provided informed consent to participate, and external annotators
were compensated for their work.

\subsection{Interface and Workflow}
Figure~\ref{fig:annotation_interface} shows the annotation workspace.
The video player supports replay and utterance-level listening.
Selecting a dialogue entry or a temporal segment links the playback
position to its editable fields. Annotators can adjust temporal
boundaries, correct speaker assignments and descriptions, and inspect
character and location references.

Annotators first watch the episode to establish its narrative context
and recurring characters. They then check character profiles and
relations, review dialogue utterances, inspect shots, and verify scene
groupings. Automated validation checks required fields, supported
categories, and temporal intervals before the annotations are returned
for final human review.

\subsection{Annotation Guidelines}
\paragraph{Dialogue and speakers.}
Each utterance is aligned to its audible interval and assigned to the
character who produces it. The visible character is not necessarily the
speaker. Annotators distinguish on-screen speech, off-screen speech,
device audio, narration, inner speech, system audio, and group speech.
Speech type and emotion are checked separately. Ambiguous utterances
are replayed to verify the voice, wording, and timing.

\paragraph{Shots and scenes.}
Shot boundaries follow visible editing cuts. A shot description records
the actions, expressions, participants, and cinematography observable
within that shot. Scene descriptions summarize the events across their
constituent shots. Changes in location or narrative time guide scene
boundaries. Location descriptions capture the setting, while scene
descriptions explain what happens there.

\paragraph{Characters and visual references.}
Names and aliases are kept consistent across dialogue, descriptions,
and relations. Character references should clearly depict the intended
character, with enough visual detail to distinguish them from other
people. Annotators replace incorrect references by selecting an
appropriate frame from the source video. Location references should
show the setting clearly and agree with its description. Vocal
descriptions record voice characteristics rather than dialogue content.

\paragraph{Relations and uncertain cases.}
A relation describes the source character's relationship to the target
character, so both its direction and wording are checked against the
narrative. Annotators record only relations supported by the video.
When a specific relation remains uncertain, they retain a broader
supported description and flag the case for review. Episode summaries
cover the main events and outcomes without introducing events outside
the video.

\subsection{Quality Control}
Automatic checks identify incomplete fields, invalid categories,
temporal errors, and inconsistent entity references. Human review
checks whether the annotations match the audiovisual evidence,
with particular attention to speaker attribution, speech type,
shot scale, scene descriptions, character references, and relation
direction. Returned annotations undergo the final manual review
described above. Corrections are revalidated before inclusion.

%% file: appendix/ethical_considerations.tex
\section{Responsible Data Use}
\label{app:responsible_data_use}

MMScript preserves character appearances and descriptions of vocal
characteristics to support narrative understanding and visual
grounding. Reference images can make performers recognizable, and
incorrect speaker or entity associations may misrepresent the source
narrative. Reusing these references in generated videos may also
produce misleading depictions of recognizable individuals. Source
audiovisual material and derived annotations remain subject to the
applicable rights and permissions. The annotation workflow and
participant arrangements are described in
Appendix~\ref{app:human_annotation}.

%% file: appendix/inference_prompts.tex
\section{Inference Prompt}
\label{app:inference_prompts}

The following pages provide the full MMScriptor inference prompt and output format, translated from the original Chinese instructions.

\begin{figure}[!ht]\centering
\includegraphics[width=\textwidth]{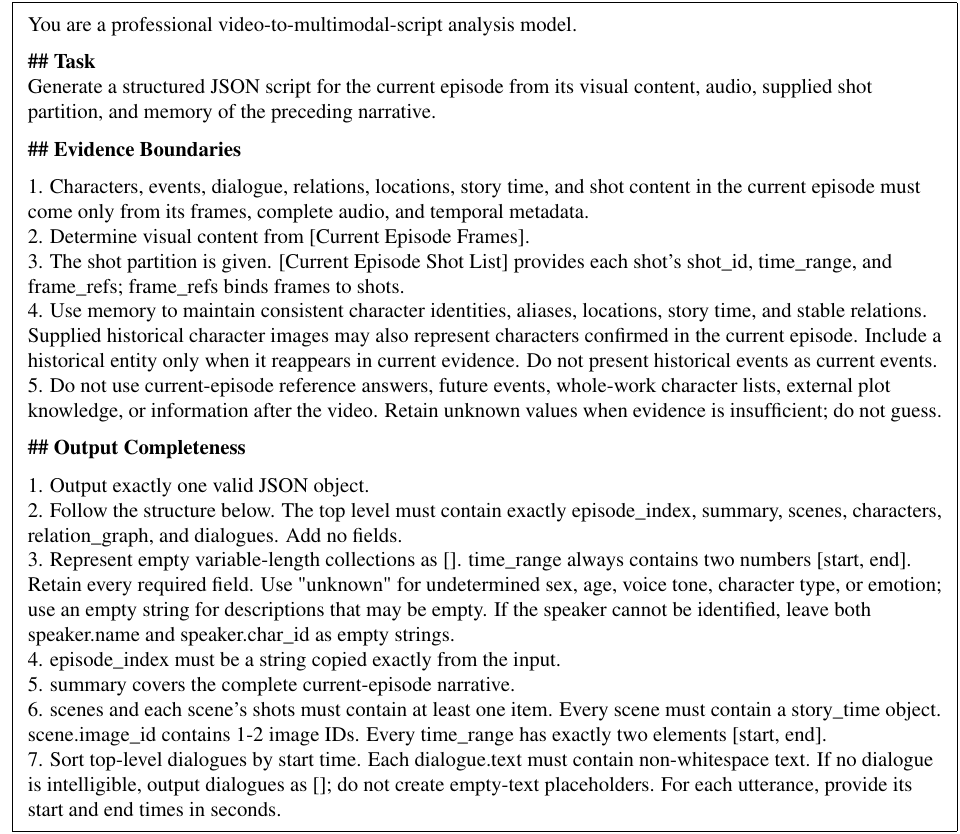}
\caption{Inference prompt (English translation).}
\label{fig:inference_prompt}
\end{figure}
\clearpage

\begin{figure}[!ht]\centering
\ContinuedFloat
\includegraphics[width=\textwidth]{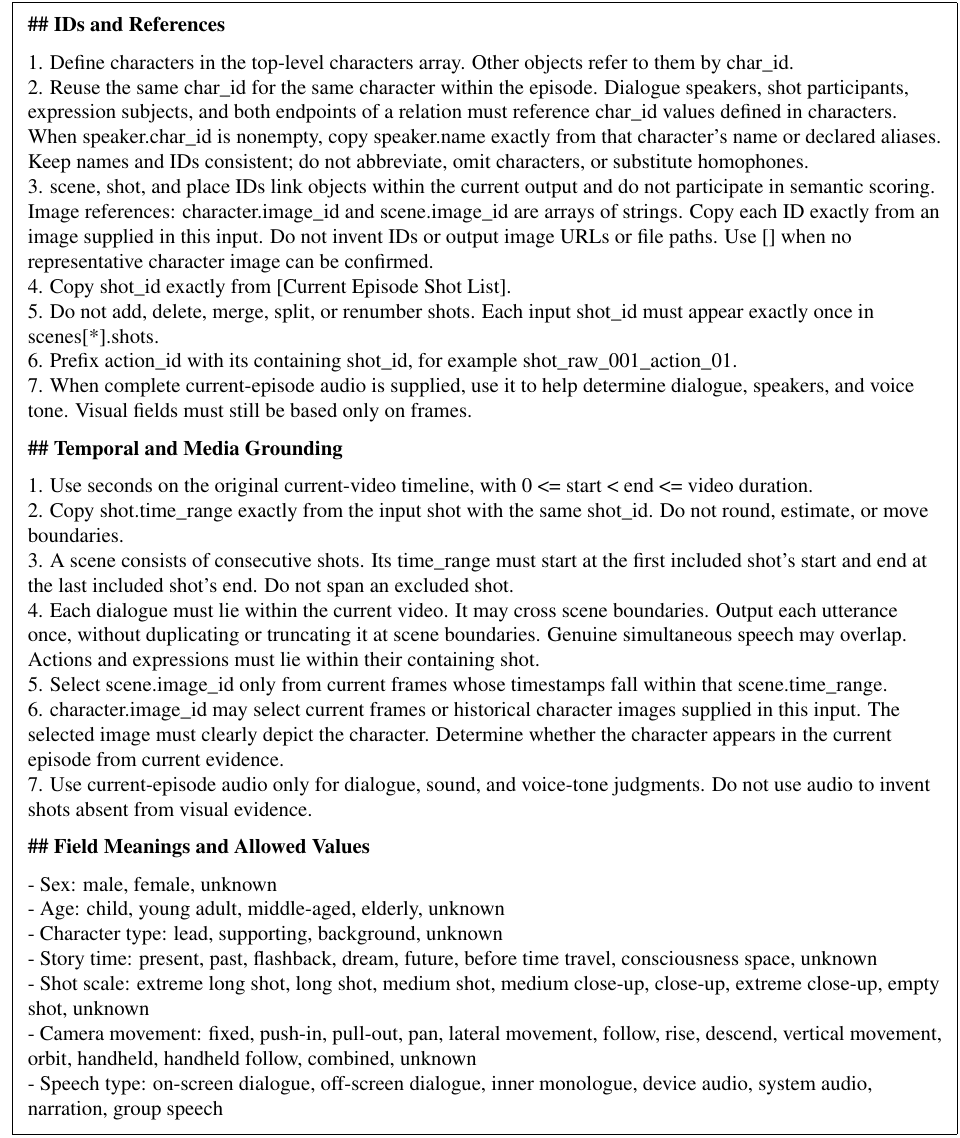}
\caption{Inference prompt (continued).}
\end{figure}
\clearpage

\begin{figure}[!ht]\centering
\ContinuedFloat
\includegraphics[width=\textwidth,height=0.92\textheight,keepaspectratio]{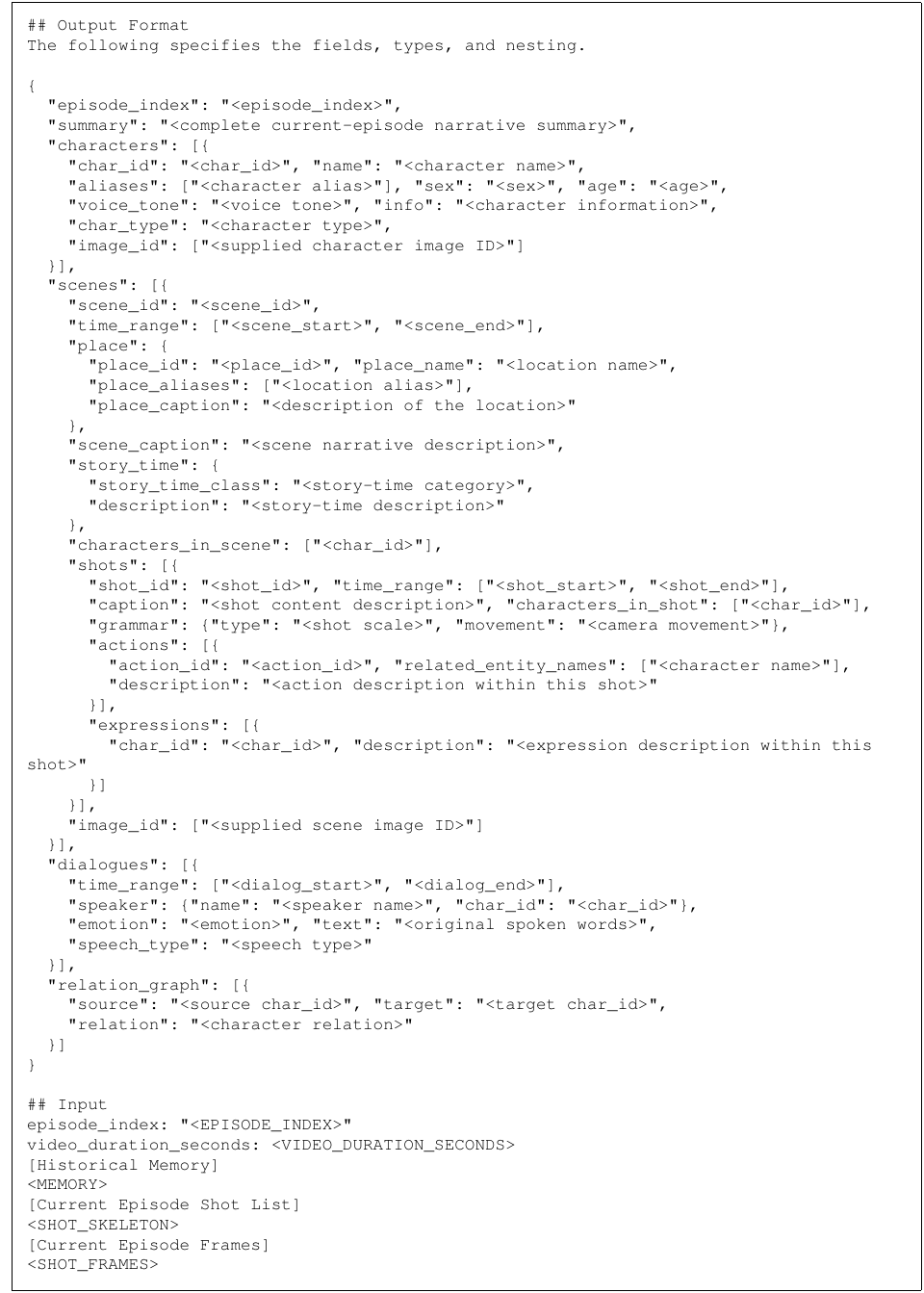}
\caption{Inference prompt (continued).}
\end{figure}

%% file: main.bbl
\begin{thebibliography}{72}
\providecommand{\natexlab}[1]{#1}
\providecommand{\url}[1]{\texttt{#1}}
\expandafter\ifx\csname urlstyle\endcsname\relax
  \providecommand{\doi}[1]{doi: #1}\else
  \providecommand{\doi}{doi: \begingroup \urlstyle{rm}\Url}\fi

\bibitem[{Alibaba Cloud}(2026)]{alibabacloud2026qwen37max}
{Alibaba Cloud}.
\newblock {Qwen3.7-Max Model Info}, 2026.
\newblock Official Model Studio model documentation; accessed October 11, 2026.

\bibitem[An et~al.(2026)An, Jia, Qiu, Zhou, Huang, Liu, Ren, Kahatapitiya, Liu,
  He, Zhang, Xiang, Yang, Belongie, and Xie]{an2025onestory}
Zhaochong An, Menglin Jia, Haonan Qiu, Zijian Zhou, Xiaoke Huang, Zhiheng Liu,
  Weiming Ren, Kumara Kahatapitiya, Ding Liu, Sen He, Chenyang Zhang, Tao
  Xiang, Fanny Yang, Serge Belongie, and Tian Xie.
\newblock {OneStory}: Coherent multi-shot video generation with adaptive
  memory.
\newblock In \emph{Proceedings of the IEEE/CVF Conference on Computer Vision
  and Pattern Recognition (CVPR)}, pages 16173--16184, 2026.

\bibitem[Asgarov et~al.(2026)Asgarov, Narasimhan, Sarker, Alomari, Tang,
  Sivakumar, Hakim, Mallampati, and Thomas]{asgarov2026nest}
Ali Asgarov, Kaushik Narasimhan, Najibul~Haque Sarker, Hani Alomari, Chia-Wei
  Tang, Anushka Sivakumar, Zaber Ibn~Abdul Hakim, Shaurya Mallampati, and Chris
  Thomas.
\newblock {NEST}: Narrative event structures in time for long video
  understanding.
\newblock In \emph{Proceedings of the 2026 Conference on Empirical Methods in
  Natural Language Processing (EMNLP)}. Association for Computational
  Linguistics, 2026.
\newblock Accepted to EMNLP 2026 (Main).

\bibitem[Bai et~al.(2025)Bai, Cai, Chen, Chen, Chen, et~al.]{bai2025qwen3vl}
Shuai Bai, Yuxuan Cai, Ruizhe Chen, Keqin Chen, Xionghui Chen, et~al.
\newblock {Qwen3-VL Technical Report}.
\newblock \emph{arXiv preprint arXiv:2511.21631}, 2025.

\bibitem[{Bytedance Seed}(2026)]{bytedanceseed2026seed20}
{Bytedance Seed}.
\newblock {Seed2.0 Model Card: Towards Intelligence Frontier for Real-World
  Complexity}, 2026.
\newblock Model card.

\bibitem[{ByteDance Seed}(2026)]{bytedanceseed2026seedance25}
{ByteDance Seed}.
\newblock {Seedance 2.5}, 2026.
\newblock Official model page. Accessed October 13, 2026.

\bibitem[Chen et~al.(2026{\natexlab{a}})Chen, Chen, Zhang, Wu, Li, Zhang, Zhou,
  and Ma]{chen2026directorbench}
Jiamin Chen, Qianben Chen, Jiawen Zhang, Yidi Wu, Yuchen Li, Xiaokun Zhang,
  Wangchunshu Zhou, and Chen Ma.
\newblock {DirectorBench: Diagnosing Long-Form Video Generation with
  Personalized Multi-Agent Evaluation}.
\newblock \emph{arXiv preprint arXiv:2605.30090}, 2026{\natexlab{a}}.

\bibitem[Chen et~al.(2026{\natexlab{b}})Chen, Dong, Zhou, Ma, Dou, Matusik, and
  Gan]{chen2026cinecrew}
Jiaben Chen, Sixun Dong, Qinhong Zhou, Raine Ma, Zhiyang Dou, Wojciech Matusik,
  and Chuang Gan.
\newblock Better call {CineCrew}: Consistent ultra-long narrative-to-film
  generation.
\newblock In \emph{Computer Vision -- ECCV 2026}, pages 338--355, Cham,
  2026{\natexlab{b}}. Springer Nature Switzerland.

\bibitem[Chen et~al.(2026{\natexlab{c}})Chen, Ding, Lin, Hua, Yao, Shi, Li,
  Liu, Zhang, Wan, and Wang]{chen2025avocado}
Xinlong Chen, Yue Ding, Weihong Lin, Jingyun Hua, Linli Yao, Yang Shi, Bozhou
  Li, Qiang Liu, Yuanxing Zhang, Pengfei Wan, and Liang Wang.
\newblock {AVoCaDO}: An audiovisual video captioner driven by temporal
  orchestration.
\newblock In \emph{International Conference on Learning Representations}, pages
  24338--24362, 2026{\natexlab{c}}.

\bibitem[Chen et~al.(2026{\natexlab{d}})Chen, Lin, Hua, Yao, Ding, Li, Zeng,
  Shi, Liu, Zhang, Wan, and Wang]{chen2026diadem}
Xinlong Chen, Weihong Lin, Jingyun Hua, Linli Yao, Yue Ding, Bozhou Li, Bohan
  Zeng, Yang Shi, Qiang Liu, Yuanxing Zhang, Pengfei Wan, and Liang Wang.
\newblock {DiaDem: Advancing Dialogue Descriptions in Audiovisual Video
  Captioning for Multimodal Large Language Models}.
\newblock In \emph{Computer Vision -- ECCV 2026}, 2026{\natexlab{d}}.
\newblock Accepted for publication.

\bibitem[Chen et~al.(2026{\natexlab{e}})Chen, Tang, Ding, Jia, Li, Zeng, Shi,
  Li, Ji, Liu, Lin, Zhang, Wan, Wang, and Tan]{chen2026capricorn}
Xinlong Chen, Jiafu Tang, Yue Ding, Yizhuo Jia, Bozhou Li, Bohan Zeng, Yang
  Shi, Shihao Li, Yiyan Ji, Qiang Liu, Weihong Lin, Yuanxing Zhang, Pengfei
  Wan, Liang Wang, and Tieniu Tan.
\newblock {CapRiCorn-1K: A Comprehensive Benchmark for Video Captioning and
  Subject Referential Consistency Across Temporal Scales}.
\newblock In \emph{Proceedings of the 2026 Conference on Empirical Methods in
  Natural Language Processing}, 2026{\natexlab{e}}.
\newblock Accepted for publication.

\bibitem[Chen et~al.(2026{\natexlab{f}})Chen, Zheng, Li, Xiao, Xu, Qiao, Fang,
  Deng, Yao, Wang, Zhang, Li, Chen, and Deng]{chen2026em2mem}
Yijun Chen, Yaqi Zheng, Yanya Li, Boyi Xiao, Buqiang Xu, Shuofei Qiao, Jizhan
  Fang, Xinle Deng, Yunzhi Yao, Xuehai Wang, Liuxin Zhang, Hui Li, Huajun Chen,
  and Shumin Deng.
\newblock {EM$^{2}$Mem: Event-Centric Multimodal Memory for Large Language
  Models}.
\newblock In \emph{Findings of the Association for Computational Linguistics:
  EMNLP 2026}, 2026{\natexlab{f}}.
\newblock Accepted for publication.

\bibitem[Deng et~al.(2026)Deng, Yin, Guo, Wang, Fang, Yuan, Yang, Wang, Liu,
  Huang, and Ma]{deng2025magref}
Yufan Deng, Yuanyang Yin, Xun Guo, Yizhi Wang, Zhiyuan Fang, Shenghai Yuan,
  Yiding Yang, Angtian Wang, Bo Liu, Haibin Huang, and Chongyang Ma.
\newblock {MAGREF}: Masked guidance for any-reference video generation with
  subject disentanglement.
\newblock In \emph{International Conference on Learning Representations}, pages
  1--32, 2026.

\bibitem[Fan et~al.(2025)Fan, Ma, Wu, Du, Li, Gao, and Li]{fan2024videoagent}
Yue Fan, Xiaojian Ma, Rujie Wu, Yuntao Du, Jiaqi Li, Zhi Gao, and Qing Li.
\newblock {VideoAgent}: A memory-augmented multimodal agent for video
  understanding.
\newblock In \emph{Computer Vision -- ECCV 2024}, pages 75--92, Cham, 2025.
  Springer Nature Switzerland.

\bibitem[{Gemini Team, Google}(2025)]{gemini-team-2025-gemini25}
{Gemini Team, Google}.
\newblock Gemini 2.5: Pushing the frontier with advanced reasoning,
  multimodality, long context, and next generation agentic capabilities.
\newblock \emph{arXiv preprint arXiv:2507.06261}, 2025.

\bibitem[Geng et~al.(2025)Geng, Zhang, Wang, Wang, Duan, and
  Zheng]{geng2025longvale}
Tiantian Geng, Jinrui Zhang, Qingni Wang, Teng Wang, Jinming Duan, and Feng
  Zheng.
\newblock {LongVALE: Vision-Audio-Language-Event Benchmark Towards Time-Aware
  Omni-Modal Perception of Long Videos}.
\newblock In \emph{Proceedings of the IEEE/CVF Conference on Computer Vision
  and Pattern Recognition (CVPR)}, pages 18959--18969, 2025.

\bibitem[{Google DeepMind}(2026{\natexlab{a}})]{googledeepmind2026gemini31pro}
{Google DeepMind}.
\newblock {Gemini 3.1 Pro Model Card}, 2026{\natexlab{a}}.
\newblock Published February 19, 2026.

\bibitem[{Google
  DeepMind}(2026{\natexlab{b}})]{googledeepmind2026gemini37flash}
{Google DeepMind}.
\newblock {Gemini 3.7 Flash Model Card}, 2026{\natexlab{b}}.
\newblock Published August 13, 2026.

\bibitem[Guo et~al.(2026)Guo, Liu, Yang, Wang, Liu, Liu, Huang, Yao, Zhang, and
  Li]{guo2026shotplan}
Su Guo, Guangce Liu, Haosen Yang, Jiepeng Wang, Cong Liu, Junqi Liu, Haibin
  Huang, Hongxun Yao, Chi Zhang, and Xuelong Li.
\newblock {ShotPlan: Cinematic Video Generation with Learnable Planning Token}.
\newblock \emph{arXiv preprint arXiv:2607.17675}, 2026.

\bibitem[Han et~al.(2025)Han, Yang, Chang, Yao, and Wang]{han2023shot2story}
Mingfei Han, Linjie Yang, Xiaojun Chang, Lina Yao, and Heng Wang.
\newblock {Shot2Story}: A new benchmark for comprehensive understanding of
  multi-shot videos.
\newblock In \emph{International Conference on Learning Representations}, pages
  41665--41677, 2025.

\bibitem[Han et~al.(2023)Han, Bain, Nagrani, Varol, Xie, and
  Zisserman]{han2023autoadii}
Tengda Han, Max Bain, Arsha Nagrani, Gul Varol, Weidi Xie, and Andrew
  Zisserman.
\newblock {AutoAD II}: The sequel - who, when, and what in movie audio
  description.
\newblock In \emph{Proceedings of the IEEE/CVF International Conference on
  Computer Vision (ICCV)}, pages 13645--13655, 2023.

\bibitem[He et~al.(2026)He, Wei, Yang, and Ordonez]{he2026entitybench}
Ruozhen He, Meng Wei, Ziyan Yang, and Vicente Ordonez.
\newblock {EntityBench}: Towards entity-consistent long-range multi-shot video
  generation.
\newblock In \emph{Conference on Neural Information Processing Systems. NeurIPS
  2026}, 2026.

\bibitem[He et~al.(2024)He, Lin, Wu, Zhang, Zhang, and Le]{he2024storyteller}
Yichen He, Yuan Lin, Jianchao Wu, Hanchong Zhang, Yuchen Zhang, and Ruicheng
  Le.
\newblock {StoryTeller: Improving Long Video Description through Global
  Audio-Visual Character Identification}.
\newblock \emph{arXiv preprint arXiv:2411.07076}, 2024.

\bibitem[Hu et~al.(2021)Hu, Shen, Wallis, Allen-Zhu, Li, Wang, Wang, and
  Chen]{hu2021lora}
Edward~J. Hu, Yelong Shen, Phillip Wallis, Zeyuan Allen-Zhu, Yuanzhi Li, Shean
  Wang, Lu Wang, and Weizhu Chen.
\newblock {LoRA}: Low-rank adaptation of large language models.
\newblock \emph{arXiv preprint arXiv:2106.09685}, 2021.

\bibitem[Hu et~al.(2026)Hu, Yu, Zhang, Su, Zhou, Zhang, Zhou, Lu, and
  Yi]{hu2025harmony}
Teng Hu, Zhentao Yu, Guozhen Zhang, Zihan Su, Zhengguang Zhou, Youliang Zhang,
  Yuan Zhou, Qinglin Lu, and Ran Yi.
\newblock Harmony: Harmonizing audio and video generation through cross-task
  synergy.
\newblock In \emph{Proceedings of the IEEE/CVF Conference on Computer Vision
  and Pattern Recognition (CVPR)}, pages 16085--16095, 2026.

\bibitem[Huang et~al.(2026)Huang, Zhang, Xia, Wang, He, Tang, Chu, Tao, Wan,
  and Jia]{huang2026unityshots}
Jiehui Huang, Yuechen Zhang, Bin Xia, Jiahao Wang, Xu He, Zhenchao Tang, Meng
  Chu, Xin Tao, Pengfei Wan, and Jiaya Jia.
\newblock {UnityShots: Memory-Driven Multi-Shot Audio-Video Generation with
  Boundary-Aware Gating}.
\newblock \emph{arXiv preprint arXiv:2606.21661}, 2026.

\bibitem[Huang et~al.(2020)Huang, Xiong, Rao, Wang, and Lin]{huang2020movienet}
Qingqiu Huang, Yu Xiong, Anyi Rao, Jiaze Wang, and Dahua Lin.
\newblock {MovieNet}: A holistic dataset for movie understanding.
\newblock In \emph{Computer Vision -- ECCV 2020}, pages 709--727, Cham, 2020.
  Springer International Publishing.

\bibitem[Huang et~al.(2024)Huang, Zhang, Xu, He, Yu, Dong, Ma, Chanpaisit, Si,
  Jiang, Wang, Chen, Chen, Wang, Lin, Qiao, and Liu]{huang2024vbenchpp}
Ziqi Huang, Fan Zhang, Xiaojie Xu, Yinan He, Jiashuo Yu, Ziyue Dong, Qianli Ma,
  Nattapol Chanpaisit, Chenyang Si, Yuming Jiang, Yaohui Wang, Xinyuan Chen,
  Ying-Cong Chen, Limin Wang, Dahua Lin, Yu Qiao, and Ziwei Liu.
\newblock {VBench++}: Comprehensive and versatile benchmark suite for video
  generative models.
\newblock \emph{arXiv preprint arXiv:2411.13503}, 2024.

\bibitem[Islam et~al.(2024)Islam, Ho, Yang, Nagarajan, Torresani, and
  Bertasius]{islam2024videorecap}
Md~Mohaiminul Islam, Ngan Ho, Xitong Yang, Tushar Nagarajan, Lorenzo Torresani,
  and Gedas Bertasius.
\newblock {Video ReCap}: Recursive captioning of hour-long videos.
\newblock In \emph{Proceedings of the IEEE/CVF Conference on Computer Vision
  and Pattern Recognition (CVPR)}, pages 18198--18208, 2024.

\bibitem[Jiang et~al.(2025)Jiang, Han, Mao, Zhang, Pan, and Liu]{jiang2025vace}
Zeyinzi Jiang, Zhen Han, Chaojie Mao, Jingfeng Zhang, Yulin Pan, and Yu Liu.
\newblock {VACE}: All-in-one video creation and editing.
\newblock In \emph{Proceedings of the IEEE/CVF International Conference on
  Computer Vision}, pages 17191--17202, 2025.

\bibitem[Kim et~al.(2026)Kim, Choi, Kim, Wi, Ko, Choi, Mun, Kim, and
  Kim]{kim2026narrascene}
Dong-Hee Kim, Seonwoo Choi, Changbeen Kim, Jungmyung Wi, Juyeon Ko, Youngju
  Choi, Il~Hyeon Mun, Hyunwoo~J. Kim, and Donghyun Kim.
\newblock {Beyond Visual Boundaries: Rethinking Scene Segmentation for Movie
  RAG}.
\newblock \emph{arXiv preprint arXiv:2608.28699}, 2026.

\bibitem[Kong et~al.(2025)Kong, Gao, Zhang, Kang, Wei, Cai, Chen, and
  Luo]{kong2025multitalk}
Zhe Kong, Feng Gao, Yong Zhang, Zhuoliang Kang, Xiaoming Wei, Xunliang Cai,
  Guanying Chen, and Wenhan Luo.
\newblock Let them talk: Audio-driven multi-person conversational video
  generation.
\newblock In \emph{Advances in Neural Information Processing Systems}, pages
  70990--71013. Curran Associates, Inc., 2025.

\bibitem[Lai et~al.(2026)Lai, Shao, Dou, Zhu, and Wang]{lai2026groundshot}
Yixuan Lai, Tianjia Shao, Weijia Dou, Siyu Zhu, and Jingdong Wang.
\newblock {GroundShot: Visually Consistent Multi-Shot Long Video Generation via
  Entity-Grounded Shot Scheduling}.
\newblock \emph{arXiv preprint arXiv:2606.20799}, 2026.

\bibitem[Li et~al.(2026)Li, Wu, Liu, Ding, Li, and Zhang]{li2026magicvideo}
Jiazheng Li, Chi-Hao Wu, Yunze Liu, Kaize Ding, Jundong Li, and Chuxu Zhang.
\newblock {Bridging Modalities, Spanning Time: Structured Memory for Ultra-Long
  Agentic Video Reasoning}.
\newblock \emph{arXiv preprint arXiv:2605.08271}, 2026.

\bibitem[Liang et~al.(2025)Liang, Su, Zhu, Liang, and Tong]{liang2025videvent}
Baoyu Liang, Qile Su, Shoutai Zhu, Yuchen Liang, and Chao Tong.
\newblock {VidEvent: A Large Dataset for Understanding Dynamic Evolution of
  Events in Videos}.
\newblock \emph{arXiv preprint arXiv:2506.02448}, 2025.

\bibitem[Lin et~al.(2024)Lin, Zala, Cho, and Bansal]{lin2023videodirectorgpt}
Han Lin, Abhay Zala, Jaemin Cho, and Mohit Bansal.
\newblock {VideoDirectorGPT}: Consistent multi-scene video generation via
  {LLM}-guided planning.
\newblock In \emph{COLM}, 2024.

\bibitem[Lin et~al.(2023)Lin, Ahmed, Li, Lin, Azarnasab, Yang, Wang, Liang,
  Liu, Lu, Liu, and Wang]{lin2023mmvid}
Kevin Lin, Faisal Ahmed, Linjie Li, Chung-Ching Lin, Ehsan Azarnasab, Zhengyuan
  Yang, Jianfeng Wang, Lin Liang, Zicheng Liu, Yumao Lu, Ce Liu, and Lijuan
  Wang.
\newblock {MM-VID: Advancing Video Understanding with GPT-4V(ision)}.
\newblock \emph{arXiv preprint arXiv:2310.19773}, 2023.

\bibitem[Mahon and Lapata(2024{\natexlab{a}})]{mahon2024modular}
Louis Mahon and Mirella Lapata.
\newblock {A Modular Approach for Multimodal Summarization of TV Shows}.
\newblock In \emph{Proceedings of the 62nd Annual Meeting of the Association
  for Computational Linguistics (Volume 1: Long Papers)}, pages 8272--8291,
  Bangkok, Thailand, 2024{\natexlab{a}}. Association for Computational
  Linguistics.

\bibitem[Mahon and Lapata(2024{\natexlab{b}})]{mahon2024screenwriter}
Louis Mahon and Mirella Lapata.
\newblock {ScreenWriter: Automatic Screenplay Generation and Movie
  Summarisation}.
\newblock \emph{arXiv preprint arXiv:2410.19809}, 2024{\natexlab{b}}.

\bibitem[Meng et~al.(2026)Meng, Ouyang, Yu, Wang, Wang, Cheng, Wang, Ma, Li,
  Chen, Zeng, Zhu, Shen, and Qu]{meng2025holocine}
Yihao Meng, Hao Ouyang, Yue Yu, Qiuyu Wang, Wen Wang, Ka~Leong Cheng, Hanlin
  Wang, Shuailei Ma, Yixuan Li, Cheng Chen, Yanhong Zeng, Xing Zhu, Yujun Shen,
  and Huamin Qu.
\newblock {HoloCine}: Holistic generation of cinematic multi-shot long video
  narratives.
\newblock In \emph{Proceedings of the IEEE/CVF Conference on Computer Vision
  and Pattern Recognition (CVPR)}, pages 461--471, 2026.

\bibitem[Mu et~al.(2026)Mu, He, Yang, Chen, Yao, Liu, Yi, Zhao, Chen, Ma, Ye,
  Yang, Deng, Tu, Li, and Linus]{mu2026scriptall}
Chenyu Mu, Xin He, Qu Yang, Wanshun Chen, Jiadi Yao, Huang Liu, Zihao Yi, Bo
  Zhao, Xingyu Chen, Ruotian Ma, Fanghua Ye, Erkun Yang, Cheng Deng, Zhaopeng
  Tu, Xiaolong Li, and Linus.
\newblock {The Script is All You Need: An Agentic Framework for Long-Horizon
  Dialogue-to-Cinematic Video Generation}.
\newblock \emph{arXiv preprint arXiv:2601.17737}, 2026.

\bibitem[{OpenAI}(2026)]{openai2026gpt54}
{OpenAI}.
\newblock {GPT-5.4 Model}, 2026.
\newblock OpenAI API documentation; accessed October 10, 2026.

\bibitem[Pu et~al.(2026)Pu, Chen, Wang, and Shan]{pu2026omniscript}
Junfu Pu, Yuxin Chen, Teng Wang, and Ying Shan.
\newblock {OmniScript: Towards Audio-Visual Script Generation for Long-Form
  Cinematic Video}.
\newblock \emph{arXiv preprint arXiv:2604.11102}, 2026.

\bibitem[Qiu et~al.(2025)Qiu, Li, Ge, Ge, Shan, and Liu]{qiu2025animeshooter}
Lu Qiu, Yizhuo Li, Yuying Ge, Yixiao Ge, Ying Shan, and Xihui Liu.
\newblock {AnimeShooter: A Multi-Shot Animation Dataset for Reference-Guided
  Video Generation}.
\newblock \emph{arXiv preprint arXiv:2506.03126}, 2025.

\bibitem[{Qwen Team}(2026)]{qwenteam2026qwen35omni}
{Qwen Team}.
\newblock {Qwen3.5-Omni Technical Report}.
\newblock \emph{arXiv preprint arXiv:2604.15804}, 2026.

\bibitem[Raajesh et~al.(2024)Raajesh, Desanur, Khan, and
  Tapaswi]{raajesh2024micap}
Haran Raajesh, Naveen~Reddy Desanur, Zeeshan Khan, and Makarand Tapaswi.
\newblock {MICap}: A unified model for identity-aware movie descriptions.
\newblock In \emph{Proceedings of the IEEE/CVF Conference on Computer Vision
  and Pattern Recognition}, pages 14011--14021, 2024.

\bibitem[Ren et~al.(2024)Ren, Yao, Li, Sun, and Hou]{ren2024timechat}
Shuhuai Ren, Linli Yao, Shicheng Li, Xu Sun, and Lu Hou.
\newblock {TimeChat: A Time-sensitive Multimodal Large Language Model for Long
  Video Understanding}.
\newblock In \emph{Proceedings of the IEEE/CVF Conference on Computer Vision
  and Pattern Recognition (CVPR)}, 2024.

\bibitem[Shi et~al.(2026)Shi, Chen, Jiang, Chen, Sheng, Liu, Zhang, Wang, Lu,
  Lu, Lu, Wu, Hu, Liu, and Xuan]{shi2026dramachain}
Haoyuan Shi, Mingtao Chen, Shuo Jiang, Ziyan Chen, Xuyi Sheng, Yiming Liu, Ying
  Zhang, Miao Wang, Jianxiang Lu, Fanyang Lu, Songyuanyi Lu, Xiele Wu, Zhichao
  Hu, Yuhong Liu, and Richeng Xuan.
\newblock {DramaChain Bench: An End-to-End Benchmark for Short-Drama
  Generation}.
\newblock \emph{arXiv preprint arXiv:2609.00646}, 2026.

\bibitem[Soldan et~al.(2022)Soldan, Pardo, Alc\'azar, Caba, Zhao, Giancola, and
  Ghanem]{soldan2022mad}
Mattia Soldan, Alejandro Pardo, Juan~Le\'on Alc\'azar, Fabian Caba, Chen Zhao,
  Silvio Giancola, and Bernard Ghanem.
\newblock {MAD}: A scalable dataset for language grounding in videos from movie
  audio descriptions.
\newblock In \emph{Proceedings of the IEEE/CVF Conference on Computer Vision
  and Pattern Recognition (CVPR)}, pages 5026--5035, 2022.

\bibitem[Tang et~al.(2025)Tang, Li, Yang, Zhuang, Sun, Li, Ma, and
  Zhang]{tang2025videosalmonn2}
Changli Tang, Yixuan Li, Yudong Yang, Jimin Zhuang, Guangzhi Sun, Wei Li, Zejun
  Ma, and Chao Zhang.
\newblock {video-SALMONN 2: Caption-Enhanced Audio-Visual Large Language
  Models}.
\newblock \emph{arXiv preprint arXiv:2506.15220}, 2025.

\bibitem[{Team Wan} et~al.(2025){Team Wan}, Wang, Ai, Wen, Mao,
  et~al.]{wan2025}
{Team Wan}, Ang Wang, Baole Ai, Bin Wen, Chaojie Mao, et~al.
\newblock Wan: Open and advanced large-scale video generative models.
\newblock \emph{arXiv preprint arXiv:2503.20314}, 2025.

\bibitem[{Tencent Hunyuan Team}(2026)]{tencent2026scriptavideo}
{Tencent Hunyuan Team}.
\newblock {Script-a-Video: Deep Structured Audio-visual Captions via Factorized
  Streams and Relational Grounding}.
\newblock \emph{arXiv preprint arXiv:2604.11244}, 2026.

\bibitem[Vicol et~al.(2018)Vicol, Tapaswi, Castrej{\'o}n, and
  Fidler]{vicol2018moviegraphs}
Paul Vicol, Makarand Tapaswi, Llu{\'i}s Castrej{\'o}n, and Sanja Fidler.
\newblock {MovieGraphs}: Towards understanding human-centric situations from
  videos.
\newblock In \emph{Proceedings of the IEEE Conference on Computer Vision and
  Pattern Recognition (CVPR)}, pages 8581--8590, 2018.

\bibitem[Wang et~al.(2026{\natexlab{a}})Wang, Shi, Li, Bian, Liu, Lu, Wang,
  Wan, Gai, and Jia]{wang2025multishotmaster}
Qinghe Wang, Xiaoyu Shi, Baolu Li, Weikang Bian, Quande Liu, Huchuan Lu, Xintao
  Wang, Pengfei Wan, Kun Gai, and Xu Jia.
\newblock {MultiShotMaster}: A controllable multi-shot video generation
  framework.
\newblock In \emph{Proceedings of the IEEE/CVF Conference on Computer Vision
  and Pattern Recognition (CVPR)}, pages 16268--16278, 2026{\natexlab{a}}.

\bibitem[Wang et~al.(2025)Wang, Li, Wei, Songxueyu, Song, Xiaxiaoqiang, Zeng,
  Chen, Liuliu, Xu, and Xu]{wang-etal-2025-long}
Xiangfeng Wang, Xiao Li, Yadong Wei, Songxueyu, Yang Song, Xiaxiaoqiang,
  Fangrui Zeng, Zaiyi Chen, Liuliu, Gu Xu, and Tong Xu.
\newblock From long videos to engaging clips: A human-inspired video editing
  framework with multimodal narrative understanding.
\newblock In \emph{Proceedings of the 2025 Conference on Empirical Methods in
  Natural Language Processing: Industry Track}, pages 2764--2781, Suzhou
  (China), 2025. Association for Computational Linguistics.

\bibitem[Wang et~al.(2026{\natexlab{b}})Wang, Chen, Hu, Yi, Hong, Feng, Cao,
  Wang, Ma, and Zhang]{wang2026personashot}
Yuji Wang, Yuheng Chen, Teng Hu, Ran Yi, Yijia Hong, Han Feng, Weijian Cao,
  Chengjie Wang, Lizhuang Ma, and Jiangning Zhang.
\newblock {PersonaShot: Benchmarking Person-Centric Narrative Continuity in
  Multi-Shot Video Generation}.
\newblock \emph{arXiv preprint arXiv:2608.16717}, 2026{\natexlab{b}}.

\bibitem[Wang et~al.(2026{\natexlab{c}})Wang, Wang, Tang, Zhang, Cao, Bian,
  Zhang, Luo, Pan, Dong, Liu, and Zhang]{wang2026avscap}
Yanghai Wang, Jiahao Wang, Jiafu Tang, Yuanxing Zhang, Zhe Cao, Hanyan Bian,
  Zijie Zhang, Weiliang Luo, Zhiyu Pan, Zixuan Dong, Jiaheng Liu, and Zhaoxiang
  Zhang.
\newblock {AVSCap: Orchestrating Audio-Visual Synergy for Omni-modal Video
  Captioning}.
\newblock \emph{arXiv preprint arXiv:2607.12820}, 2026{\natexlab{c}}.

\bibitem[Wei et~al.(2026)Wei, Yang, Wang, Pan, Zhang, Zhang, Zhang, Xu, Liao,
  and Lou]{wei2026complementary}
Xianghan Wei, Xiaoda Yang, Zhi Wang, An Pan, Daoan Zhang, Huayi Zhang, Yan
  Zhang, Wei Xu, Zishun Liao, and Jianwen Lou.
\newblock {Complementary Retrieval-Augmented Prompting for Consistent Long-Form
  Video Generation}.
\newblock \emph{arXiv preprint arXiv:2609.37407}, 2026.

\bibitem[Wu et~al.(2026)Wu, Feng, Li, Gong, Yin, and Yue]{wu2026avcap}
Mingyang Wu, Kaituo Feng, Bohao Li, Kaixiong Gong, Zihao Yin, and Xiangyu Yue.
\newblock {AVCap: Reinforcing Audio-Video Joint Caption with Detail-Aware
  Reward}.
\newblock \emph{arXiv preprint arXiv:2608.06930}, 2026.

\bibitem[Wu et~al.(2025)Wu, Liu, Zhu, Xia, Feng, Wang, Lin, Shen, and
  Shou]{wu2025moviebench}
Weijia Wu, Mingyu Liu, Zeyu Zhu, Xi Xia, Haoen Feng, Wen Wang, Kevin~Qinghong
  Lin, Chunhua Shen, and Mike~Zheng Shou.
\newblock {MovieBench}: A hierarchical movie level dataset for long video
  generation.
\newblock In \emph{Proceedings of the IEEE/CVF Conference on Computer Vision
  and Pattern Recognition (CVPR)}, pages 28984--28994, 2025.

\bibitem[Xu et~al.(2025)Xu, Guo, Hu, Chu, Wang, et~al.]{xu2025qwen3omni}
Jin Xu, Zhifang Guo, Hangrui Hu, Yunfei Chu, Xiong Wang, et~al.
\newblock {Qwen3-Omni Technical Report}.
\newblock \emph{arXiv preprint arXiv:2509.17765}, 2025.

\bibitem[Yang et~al.(2023)Yang, Nagrani, Seo, Miech, Pont-Tuset, Laptev, Sivic,
  and Schmid]{yang2023vid2seq}
Antoine Yang, Arsha Nagrani, Paul~Hongsuck Seo, Antoine Miech, Jordi
  Pont-Tuset, Ivan Laptev, Josef Sivic, and Cordelia Schmid.
\newblock {Vid2Seq}: Large-scale pretraining of a visual language model for
  dense video captioning.
\newblock In \emph{Proceedings of the IEEE/CVF Conference on Computer Vision
  and Pattern Recognition (CVPR)}, pages 10714--10726, 2023.

\bibitem[Yao et~al.(2026)Yao, Wei, Zhang, Li, Chen, Song, Wang, Ouyang, Liu,
  Kong, Liu, Wan, Gai, Zhang, and Sun]{yao2026timechatcaptioner}
Linli Yao, Yuancheng Wei, Yaojie Zhang, Lei Li, Xinlong Chen, Feifan Song,
  Ziyue Wang, Kun Ouyang, Yuanxin Liu, Lingpeng Kong, Qi Liu, Pengfei Wan, Kun
  Gai, Yuanxing Zhang, and Xu Sun.
\newblock {TimeChat-Captioner}: Scripting multi-scene videos with time-aware
  and structural audio-visual captions.
\newblock In \emph{Proceedings of the 43rd International Conference on Machine
  Learning}, pages 147673--147693. PMLR, 2026.

\bibitem[Ye et~al.(2025)Ye, Wang, Song, Zhou, Li, and Bu]{ye2025focusedad}
Xiaojun Ye, Chun Wang, Yiren Song, Sheng Zhou, Liangcheng Li, and Jiajun Bu.
\newblock {FocusedAD: Character-centric Movie Audio Description}.
\newblock \emph{arXiv preprint arXiv:2504.12157}, 2025.

\bibitem[Yue et~al.(2025)Yue, Zhang, Wang, and Jin]{yue2025movie101v2}
Zihao Yue, Yepeng Zhang, Ziheng Wang, and Qin Jin.
\newblock Movie101v2: Improved movie narration benchmark.
\newblock In \emph{Proceedings of the 63rd Annual Meeting of the Association
  for Computational Linguistics (Volume 1: Long Papers)}, pages 17081--17095,
  Vienna, Austria, 2025. Association for Computational Linguistics.

\bibitem[Zhang et~al.(2025{\natexlab{a}})Zhang, Lei, Liu, Leng, Liu, Gao, Liu,
  and Wang]{zhang2025seriesbench}
Chenkai Zhang, Yiming Lei, Zeming Liu, Haitao Leng, ShaoGuo Liu, Tingting Gao,
  Qingjie Liu, and Yunhong Wang.
\newblock {SeriesBench}: A benchmark for narrative-driven drama series
  understanding.
\newblock In \emph{Proceedings of the IEEE/CVF Conference on Computer Vision
  and Pattern Recognition}, pages 28995--29004, 2025{\natexlab{a}}.

\bibitem[Zhang et~al.(2026{\natexlab{a}})Zhang, Wu, Liu, Zhong, Wei, Ye, Liu,
  and Liang]{zhang2026muss}
Haojie Zhang, Di Wu, Bingyan Liu, Linjie Zhong, Yuancheng Wei, Xingsong Ye,
  Nanqing Liu, and Yaling Liang.
\newblock {MuSS: A Large-Scale Dataset and Cinematic Narrative Benchmark for
  Multi-Shot Subject-to-Video Generation}.
\newblock \emph{arXiv preprint arXiv:2604.23789}, 2026{\natexlab{a}}.

\bibitem[Zhang et~al.(2025{\natexlab{b}})Zhang, Jiang, Wang, Fang, Zhi, Yan,
  Kang, Lu, and Pan]{zhang2025storymem}
Kaiwen Zhang, Liming Jiang, Angtian Wang, Jacob~Zhiyuan Fang, Tiancheng Zhi,
  Qing Yan, Hao Kang, Xin Lu, and Xingang Pan.
\newblock {StoryMem: Multi-shot Long Video Storytelling with Memory}.
\newblock \emph{arXiv preprint arXiv:2512.19539}, 2025{\natexlab{b}}.

\bibitem[Zhang et~al.(2026{\natexlab{b}})Zhang, Jia, Liu, Weng, Li, and
  Shi]{zhang2025stagegeneration}
Peixuan Zhang, Zijian Jia, Kaiqi Liu, Shuchen Weng, Si Li, and Boxin Shi.
\newblock {STAGE}: Storyboard-anchored generation for cinematic multi-shot
  narrative.
\newblock In \emph{Proceedings of the IEEE/CVF Conference on Computer Vision
  and Pattern Recognition (CVPR)}, pages 659--669, 2026{\natexlab{b}}.

\bibitem[Zhang et~al.(2026{\natexlab{c}})Zhang, Wen, Chen, Tang, He, Shao, Zhu,
  Liu, Shi, Chen, Zhang, and Li]{zhang2026multirefcompass}
Xiaohan Zhang, Yuqing Wen, Junlin Chen, Yuqi Tang, Yiting He, Lizhuo Shao,
  Weiming Zhu, Tengfei Liu, Yang Shi, Jialu Chen, Yuanxing Zhang, and Huaxiong
  Li.
\newblock {MultiRef-Compass: Towards Comprehensive Evaluation of
  Multi-Reference-to-Audio-Video Generation}.
\newblock \emph{arXiv preprint arXiv:2607.14189}, 2026{\natexlab{c}}.

\bibitem[Zhao et~al.(2025)Zhao, Liu, Wang, Chen, Wang, Chen, Zhang, and
  Shen]{zhao2024moviedreamer}
Canyu Zhao, Mingyu Liu, Wen Wang, Weihua Chen, Fan Wang, Hao Chen, Bo Zhang,
  and Chunhua Shen.
\newblock {MovieDreamer}: Hierarchical generation for coherent long visual
  sequences.
\newblock In \emph{International Conference on Learning Representations}, pages
  50060--50090, 2025.

\bibitem[Zhou et~al.(2026)Zhou, Du, Xu, Wang, Zhuang, Zhang, Li, Hu, Su, and
  Chen]{zhou2026videomemory}
Jinsong Zhou, Yihua Du, Xinli Xu, Luozhou Wang, Zijie Zhuang, Yehang Zhang,
  Shuaibo Li, Xiaojun Hu, Bolan Su, and Ying-cong Chen.
\newblock {VideoMemory: Toward Consistent Video Generation via Memory
  Integration}.
\newblock \emph{arXiv preprint arXiv:2601.03655}, 2026.

\end{thebibliography}
